\documentclass[10pt,reqno]{amsart}
\usepackage{companypaper}
\usepackage{algorithm}
\usepackage{algorithmic}
\usepackage{natbib}
\usepackage{hyphenat}
\usepackage{enumitem}
\usepackage{verbatim}

\makeatletter
\pretocmd{\@settitle}{\let\uppercasenonmath\@gobble}{}{}
\patchcmd{\@settitle}{\bfseries}{\bfseries\LARGE}{}{}
\pretocmd{\@setauthors}{\let\MakeUppercase\@firstofone}{}{}
\patchcmd{\@setauthors}{\centering\footnotesize}{\centering\large}{}{}
\apptocmd{\@setauthors}{}{}{}
\renewcommand{\@setaddresses}{}
\renewcommand{\@setdate}{%
  \noindent\normalfont\footnotesize
  \textsuperscript{1}Fujitsu Limited,~ 
  \textsuperscript{2}RIKEN Center for AIP,~
  \textsuperscript{3}Institute of Science Tokyo,~
  \textsuperscript{4}Tokai University,~
  \textsuperscript{5}The University of Tokyo\par
  \vskip 2pt
}
\makeatother

\usepackage{pifont}
\usepackage{booktabs}
\usepackage{multirow}
\usepackage{threeparttable}
\usepackage{array}
\usepackage{wrapfig}
\usepackage{tabularx}

\usepackage{fontawesome5}

\newtcolorbox{codebox}[1][]{
  sharp corners,
  colback=PyCodeBg,
  colframe=PyCodeBg,
  boxrule=0pt,
  left=0mm, right=0mm, top=1mm, bottom=1mm,
  #1
}

\usepackage{newfloat}
\DeclareFloatingEnvironment[
  fileext=loc,
  listname={List of Codes},
  name=Code,
  placement=t,
]{codefloat}

\usepackage{nicefrac}
\usepackage{physics2}
\usepackage{fixdif, derivative}
\usephysicsmodule{ab}

\CompanyLogo{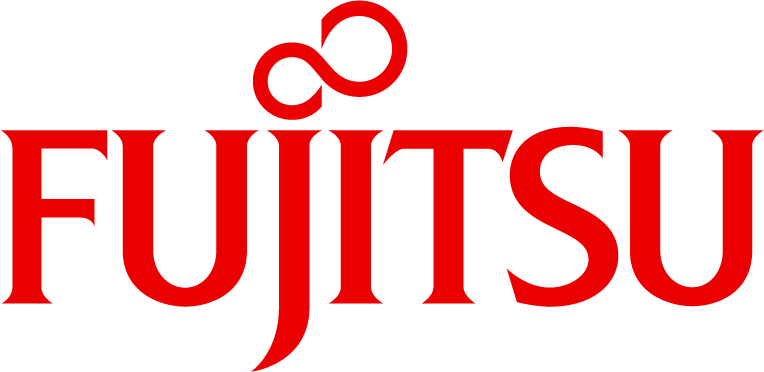}
\CompanyLogoHeight{11mm}
\CompanyHeaderText{Fujitsu Limited}
\CompanyDocType{}
\CompanyClassification{}
\CompanySubtitle{}

\title{GraphDDR: Divide-Distill-Route Framework for Large-Scale Graphs}

\author{%
  Mohit Meena$^{*}$ \quad
  Yash Punjabi$^{*}$ \\[4pt]
  Mahesh Chandran \\[4pt]
  Fujitsu Research of India, Bangalore \\[2pt]
  \texttt{\{mohitkumar.meena, yash.punjabi, mahesh.chandran\}@fujitsu.com} \\
}

\begin{document}

\maketitle
\renewcommand{\thefootnote}{\fnsymbol{footnote}}
\footnotetext{$^*$Equal Contribution.}
\begin{center}
\small
\end{center}

\begin{abstract}
  Training graph neural networks (GNNs) on web-scale graphs remains challenging due to both the computational demands of message passing and the structural heterogeneity of large graphs. Existing scalable approaches primarily address computational constraints through neighborhood sampling, propagation precomputation, graph partitioning, or distributed training, while typically optimizing a single model uniformly across structurally diverse regions. To address this limitation, we propose \textbf{GraphDDR}, a modular \textbf{D}ivide-\textbf{D}istill-\textbf{R}oute framework that integrates structure-aware partitioning, knowledge distillation, and sparse routing for scalable graph learning. In the Divide stage, GraphDDR introduces Structure-Regime Partitioning (SRP), which groups regions with similar connectivity patterns into balanced, locality-preserving partitions for parallel GNN teacher training. In the Distill stage, teachers within each structural regime are consolidated into a student expert through Upper Confidence Bound (UCB)-guided multi-teacher distillation, which adaptively selects informative supervision at low computational cost. Finally, the Route stage uses a lightweight sparse router to select relevant experts based on node features and connectivity information from a compact inter-partition graph, capturing cross-partition context without full-graph message passing. This decoupled design supports evolving real-world graphs by incorporating new experts while updating only the router and task head. Experiments on large-scale node classification and link prediction benchmarks demonstrate that GraphDDR achieves competitive or superior performance while reducing computational cost and memory consumption.
\end{abstract}

\section{Introduction}
\begin{figure}[t]
  \centering
  \includegraphics[width=0.60\textwidth]{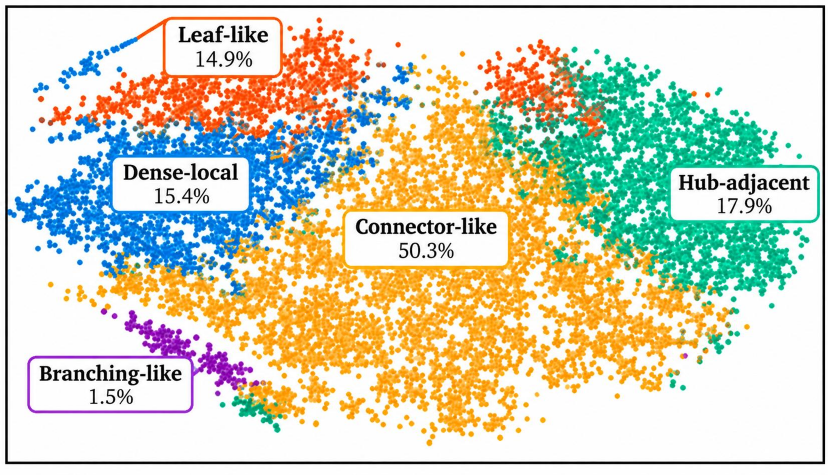} 
\caption{\textbf{Structural diversity in ogbn-products.}
Label-free node-level structural descriptors are clustered
over the full graph. A proportional subset is visualized
using t-SNE, with colors indicating five structural groups
and percentages their prevalence across the full graph.}
  \label{fig:motivation}
\end{figure}
Graph Neural Networks (GNNs) have become fundamental to graph representation learning, yet scaling them to graphs with hundreds of millions of nodes and billions of edges remains challenging. At web scale, storing graph structures and node features strains GPU memory, while repeated message passing incurs substantial computational and communication overhead
\cite{zheng2020distdgl,lerer2019pytorch}. However, computational
efficiency addresses only part of the problem. Large graphs
also exhibit considerable structural heterogeneity, with
neighborhoods differing markedly in connectivity patterns
and local organization
\cite{xu2018powerful,alon2020bottleneck}.
As illustrated in Fig.~\ref{fig:motivation}, even
\texttt{ogbn-products}, comprising 2.4 million nodes and
61.8 million edges, exhibits distinct structural archetypes,  ranging from densely interconnected regions to hub-adjacent and connector-like neighborhoods. The presence of such diversity at a fraction of web scale underscores the need for approaches that not only make large-scale computation tractable but also capture and exploit the knowledge embedded in structurally distinct graph regions.

 Prior work on scalable graph learning has mainly focused on making end-to-end training of such monolithic models feasible, e.g., through neighborhood sampling \cite{hamilton2017inductive,chen2018fastgcn,zeng2019graphsaint}, graph partitioning \cite{chiang2019cluster}, propagation precomputation \cite{wu2019simplifying, frasca2020sign} or distributed execution frameworks \cite{zheng2020distdgl}. While these strategies substantially improve scalability, they leave the core modeling issue largely unresolved, namely the mismatch between a single global GNN and the multi-regime structure of web-scale graphs, and they come at the cost of increased gradient conflicts, engineering complexity, and resource usage~\cite{wu2020comprehensive}.
A complementary direction is to train specialized models on different graph regions and transfer their knowledge through distillation. Prior work
has shown that multi-teacher knowledge distillation (MTKD) can better preserve localized expertise than direct weight merging~\cite{dalili2025model}. However, existing MTKD methods on graphs~\cite{zhang2021rod,zhang2022multi,huo2023t2,guo2023boosting, tian2025knowledge} typically combine teachers without explicitly considering their structural compatibility. Distilling knowledge from teachers trained on structurally dissimilar regions can therefore introduce conflicting supervision signals and cause negative transfer~\cite{liu5084903distilling}. Although, attention-based fusion can reduce such conflicts but its computational cost increases with the number of teachers~\cite{zhang2022multi}, making it difficult to scale to large teacher ensembles. 

Beyond knowledge consolidation, the mixture-of-experts
(MoE) paradigm offers a complementary approach by
routing each input to a sparse subset of specialized
experts~\cite{shazeer2017outrageously,wang2023gmoe}.
However, existing graph MoE methods may require full-graph
expert pretraining~\cite{ma2024mixture,meena2026self}
or expensive structural encodings for routing
\cite{meena2026self}. These limitations expose a critical
gap between scalable graph computation and effective
knowledge specialization. \emph{How can structurally
coherent local models be learned, their knowledge
consolidated without conflicting supervision, and the
resulting experts selectively combined without
expensive full-graph computation?}

To bridge this gap, we propose \textbf{GraphDDR}, a modular
\emph{\textbf{D}ivide-\textbf{D}istill-\textbf{R}oute} framework that integrates
structural specialization, knowledge consolidation, and
sparse expert routing. In the \emph{Divide} stage, we
introduce Structure-Regime Partitioning (SRP), which
organizes structurally similar graph regions into balanced,
locality-preserving partitions, enabling independent GNN
teachers to learn from coherent structural regimes.
A compact inter-partition graph also preserves coarse
connectivity information across partition boundaries.
In the \emph{Distill} stage, teachers within each regime
are consolidated into a single student expert using
Upper Confidence Bound (UCB)-guided multi-teacher
distillation, which adaptively selects one teacher per
update to reduce computational overhead. We further
establish a theoretical bound relating teacher
predictive disagreement to distillation-gradient
conflict, characterizing the conditions for compatible
supervision. Finally, the \emph{Route} stage combines
the frozen student experts through a lightweight sparse
router conditioned on node features and inter-partition
connectivity, enabling adaptive expert selection without
full-graph message passing. 
This decoupled design also
supports incremental expert expansion by incorporating
new experts while updating only the router and task head.
Experiments on large-scale node classification and link
prediction benchmarks demonstrate that GraphDDR achieves
strong performance with substantially lower
computational costs.
The main contributions of our work are as follows:
\begin{itemize}
\item We propose a novel \emph{Divide-Distill-Route}
paradigm that decouples structure-aware local learning,
efficient knowledge consolidation, and inter-partition-aware
sparse routing for scalable learning on structurally diverse graphs.

    \item We introduce Structure-Regime Partitioning
    (SRP), which forms balanced, locality-preserving
    partitions organized by structural similarity,
    enabling scalable training of specialized GNN teachers.

    \item We develop  multi-teacher
    distillation with UCB-guided teacher selection,
    supported by a theoretical analysis relating
    predictive disagreement to gradient conflict.

    \item We design inter-partition-aware sparse
    routing that combines frozen experts using lightweight
    connectivity information, enabling adaptive expert
    selection and incremental expansion without retraining
    existing experts.
\end{itemize}

\section{Related Work}

\subsection{Scalable Graph Learning}
Conventional GNNs like GCN~\cite{kipf2016semi},
GraphSAGE (or SAGE)~\cite{hamilton2017inductive},
GAT~\cite{velivckovic2018graph}, and
GIN~\cite{xu2018powerful}, rely on neighborhood
aggregation that becomes expensive at scale.
Scalable approaches reduce these costs through
neighborhood sampling~\cite{chen2018fastgcn},
subgraph-based training~\cite{chiang2019cluster,zeng2019graphsaint},
distributed execution~\cite{zheng2020distdgl,zheng2022distributed},
and propagation precomputation
\cite{wu2019simplifying,frasca2020sign,zhang2022graph}.
More recently, TOP~\cite{shi2025accurate} exploits
message invariance to reduce out-of-batch propagation,
while ScaleGNN~\cite{li2026scalegnn} adaptively fuses
multi-hop features and masks redundant neighbors.
Despite these advances, scalable GNN methods largely
optimize information propagation within shared models.
Meanwhile, conventional graph partitioning
\cite{karypis1998fast,tsourakakis2014fennel}
emphasizes locality and workload balance rather than
forming structurally coherent training domains for
specialized learning.

\subsection{Knowledge Distillation on Graphs}
Knowledge distillation transfers knowledge from a high-capacity teacher to a compact student via soft predictions or intermediate representations~\cite{hinton2015distilling}. Graph KD methods follow offline~\cite{wu2022kdga,yan2020tinygnn,yang2020lsp,zhang2022glnn} or online~\cite{zhang2021rod,feng2022freekd} paradigms, predominantly under a single-teacher formulation~\cite{tian2023nosmog,yang2022gkd,yu2022sail}. Recent extensions explore multi-teacher and adaptive distillation across locality scales~\cite{zhang2021rod,zhang2022multi}, node types~\cite{yun2022lte4g}, and GNN architectures~\cite{liu5084903distilling}. However, as surveyed in~\cite{tian2025knowledge}, these methods rely on sequential distillation or attention-heavy fusion, limiting scalability to large teacher sets, and critically, none account for structural compatibility between teachers prior to distillation, risking conflicting supervision signals.
\subsection{Mixture-of-Experts for Graphs}
MoE models scale capacity by routing inputs to a sparse expert
subset via a learnable gating
mechanism~\cite{jacobs1991adaptive,shazeer2017outrageously,fedus2022switch}.
Extensions to graph learning include multi-hop expert
aggregation~\cite{wang2023gmoe}, distribution shift
mitigation~\cite{wu2023graphmetro}, depth-sensitivity
adaptation~\cite{yao2025moe}, non-Euclidean expert
representations~\cite{guo2025graphmore}, and link-prediction
routing~\cite{ma2024mixture}. More closely related, SAGMM~\cite{meena2026self}
jointly learns topology-aware gating with full-graph pretrained
experts, and RbM~\cite{rumiantsev2024graph} distills a single pretrained GNN teacher
into an MoE student.
Despite these advances, many existing graph MoE methods rely on full-graph
pretraining, jointly optimize experts-router weights, and depend on
computationally expensive global structural features for routing, making them impractical at web scale.


In summary, jointly ensuring structural coherence,
limiting conflicting supervision, and enabling
cross-partition-aware expert routing remains
underexplored at web scale.

\begin{figure*}[t]
  \centering
  \includegraphics[width=0.98\textwidth]{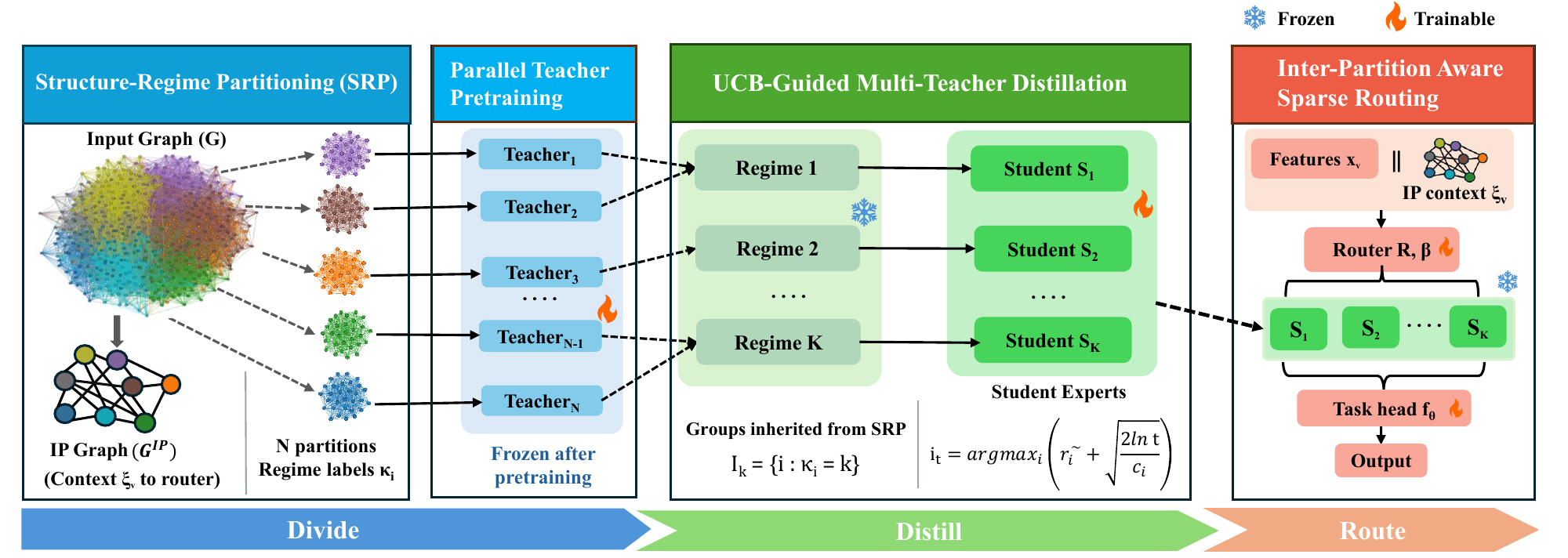}  
\caption{\textbf{Overview of GraphDDR.}
\textbf{Divide} constructs structurally coherent partitions,
trains local GNN teachers, and builds an inter-partition graph.
\textbf{Distill} consolidates regime-wise teachers into student
experts through UCB-guided distillation.
\textbf{Route} combines frozen experts using inter-partition-aware
sparse routing.}

  \label{fig:architecture}
\end{figure*}
\section{Methodology}
\label{sec:method}

GraphDDR builds on a simple premise: structurally distinct regions of a
web-scale graph are better served by specialized models learned locally and
consolidated by structural compatibility than by a single global GNN. This
raises three questions. \textbf{(1)} \emph{How should the graph be partitioned so
that each piece fits on one GPU while remaining structurally coherent?}
\textbf{(2)} \emph{How can local models be consolidated without conflicting
supervision?} \textbf{(3)} \emph{How can each node access the appropriate experts
after cross-partition edges are removed?}

GraphDDR addresses these important questions through three decoupled stages
(Fig.~\ref{fig:architecture}, Algorithm~\ref{alg:graphddr}):
\emph{Divide} constructs regime-coherent partitions and trains one teacher
per partition (Sec.~\ref{sec:partitioning}), \emph{Distill} compresses the
teachers within each regime into a single student expert
(Sec.~\ref{sec:ucb-distill}), and \emph{Route} combines the frozen experts
through sparse routing (Sec.~\ref{router_training_section}). Divide also
produces two signals that connect the stages: partition regime labels
determine which teachers are distilled together, while the inter-partition
graph provides Route with the coarse global structure lost during
partitioning. No stage performs message passing over the full graph.
\paragraph{Notation.}
Let $\mathcal{G}=(\mathcal{V},\mathcal{E})$ denote a graph with node set
$\mathcal{V}$, edge set $\mathcal{E}$, and
$n=|\mathcal{V}|$ nodes. Each node has a $d$-dimensional feature vector,
collected in $\mathbf{X}\in\mathbb{R}^{n\times d}$, with
$\mathbf{x}_v$ denoting the features of node $v$. We write
$\mathcal{N}(v)$ for the neighbors of $v$ and
$\deg(v)=|\mathcal{N}(v)|$ for its degree. For any
$\mathcal{U}\subseteq\mathcal{V}$, $\mathcal{G}[\mathcal{U}]$ denotes the
subgraph induced by the nodes in $\mathcal{U}$. We consider node
classification over $C$ classes and link prediction, and use $\mathcal{Q}$
to denote the corresponding training targets, i.e., labeled training nodes
or training edges. Finally, $[M]=\{1,\ldots,M\}$ denotes an index set of
size $M$.
\subsection{Divide: Structure-Regime Partitioning and Teacher Pretraining}
\label{sec:partitioning}
In GraphDDR, graph partitioning generates training domains in
which independent GNN teachers specialize, and its knowledge is subsequently consolidated into student experts. 
A \emph{structural regime} denotes a group of graph regions
characterized by similar local connectivity patterns. Effective partitioning must therefore satisfy two requirements. Firstly,
it must preserve local neighborhoods to provide meaningful
message-passing context. Secondly, it must ensure structural
coherence so that each teacher learns from a distinct regime
rather than a mixture of different structural patterns.
Conventional partitioners primarily optimize locality and
workload balance. Random partitioning~\cite{zhu2025simplifying}
disrupts local connectivity, while METIS~\cite{karypis1998fast}
and FENNEL~\cite{tsourakakis2014fennel} preserve locality
without explicitly considering the structural composition
of partitions. Grouping teachers after training cannot fully
resolve this limitation, as teachers trained on mixed
partitions may already capture conflicting structural
patterns (Fig.~\ref{fig:motivation}). We therefore identify
structural regimes within small, locality-preserving
microregions before assembling balanced partitions,
each belonging to a single regime.

\subsubsection{Structure-Regime Partitioning (SRP)}
Given the number of partitions $N$, chosen as the smallest value for which a
teacher fits on one available GPU, SRP first runs FENNEL~\cite{tsourakakis2014fennel} with $M=\eta N$ parts. The
overpartitioning factor $\eta>1$ makes the resulting microregions
$\{\mathcal{U}_\mu\}_{\mu=1}^{M}$ small enough to be structurally uniform yet
large enough to yield stable statistics. Each microregion is then summarized
by the label-free descriptor
\begin{equation}
\mathbf{s}_\mu=\big[\,\overline{\ell}_\mu,\ \mathrm{std}_\mu(\ell),\
\mathrm{CV}_\mu(\deg),\ \overline{\deg}^{\,\mathrm{int}}_\mu,\
r^{\mathrm{bdry}}_\mu\,\big]^{\top}\in\mathbb{R}^{5},
\label{eq:srp_descriptor}
\end{equation}
where $\ell(v)=\log(1+\deg(v))$ compresses the heavy-tailed node degrees
typical of web-scale graphs onto a scale where mean and spread are
meaningful. The first two entries of $\mathbf{s}_\mu$ are the mean and
standard deviation of $\ell$ over $\mathcal{U}_\mu$, capturing its
connectivity scale and spread. The third entry, $\mathrm{CV}_\mu(\deg)$, is
a scale-free measure of degree heterogeneity. The remaining two entries,
$\overline{\deg}^{\,\mathrm{int}}_\mu$ and $r^{\mathrm{bdry}}_\mu$, are the
mean internal degree and the fraction of edges crossing the boundary. Together they
capture the scale and heterogeneity of connectivity, internal cohesion, and
exposure to the rest of the graph, using one pass over $\mathcal{E}$ and no
labels, features, or spectral quantities. Next, SRP standardizes the descriptors and clusters them with
$k$-means~\cite{mcqueen1967some}. The number of regimes $K$ is chosen from
the same descriptor space, by the value $K'$ that maximizes the mean
silhouette coefficient $\mathrm{Sil}(K')$ over candidate cluster counts,
\begin{equation*}
K=\arg\max_{K'\in\{2,\dots,N\}}\mathrm{Sil}(K'),
\label{eq:regime_selection}
\end{equation*}
and every microregion receives the regime label of its assigned cluster, a
value in $[K]$.  Since $K$ also fixes
the number of student experts (Sec.~\ref{sec:ucb-distill}), the size of the
expert pool is determined by the structure of the graph rather than tuned per
dataset. Finally, SRP allocates partitions to each regime in proportion to
its training workload $W_k$, defined by the number of labeled
training nodes for node classification or training edges for
link prediction.
\begin{equation}
N_k\approx N\,\frac{W_k}{\sum_{k'=1}^{K}W_{k'}},\qquad N_k\ge 1,\qquad
\sum_{k=1}^{K}N_k=N,
\label{eq:regime_allocation}
\end{equation}
and merges the microregions of each regime into $N_k$ partitions of
approximately equal workload, preferring to merge microregions that share
many edges. Since each partition is assembled from approximately $\eta$ microregions,
this merge step has enough flexibility to balance workload across
partitions while preserving the locality already established among the
microregions. The output is $N$ disjoint subgraphs
$\{\mathcal{G}_i\}_{i=1}^{N}$, each labeled with its regime
$\kappa_i\in[K]$. The overall cost of SRP is $\mathcal{O}(|\mathcal{E}|+|\mathcal{V}|M)$,
combining the FENNEL pass with the descriptor computation of
Eq.~\eqref{eq:srp_descriptor}. The subsequent clustering, regime allocation,
and merge step all operate on the $M \ll |\mathcal{V}|$ microregions rather
than on $\mathcal{V}$ or $\mathcal{E}$ directly, so they add negligible cost
and SRP remains lightweight in practice.
Table~\ref{tab:partitioning} quantifies these trade-offs, showing that SRP
substantially improves edge retention over random partitioning (RP) while remaining
considerably cheaper than METIS.

\begin{table}[t]
\centering
\small
\setlength{\tabcolsep}{3pt}
\caption{Comparison of partitioning methods. Edge Ret. denotes the percentage of edges retained within partitions, and Peak Mem. (GB) denotes peak CPU memory usage.}
\label{tab:partitioning}
\begin{tabular}{@{}llrrr@{}}
\toprule
\textbf{Dataset} & \textbf{Method}
& \textbf{Time (s)}
& \textbf{Peak Mem. (GB)}
& \textbf{Edge Ret. (\%)} \\
\midrule

\multirow{3}{*}{\shortstack[l]{ogbn-\\products}}
& RP           & 5   & 3.85   & 9.12 \\
& METIS        & 83           & 19.27           & 90.61 \\
& \textbf{SRP (Ours)} & 12           & 6.58            & 73.21 \\

\midrule

\multirow{3}{*}{\shortstack[l]{ogbn-\\papers100M}}
& RP           & 199 & 32.69  & 4.81 \\
& METIS        & 4837         & 486.89          & 77.60 \\
& \textbf{SRP (Ours)} & 478          & 107.6           & 62.71 \\

\bottomrule
\end{tabular}
\end{table}

\subsubsection{Inter-partition graph.}
Disjoint partitions discard every edge that crosses a boundary, and with
it the information of where each region sits in the global graph. GraphDDR
records this information in the same pass over $\mathcal{E}$, as a weighted
inter-partition graph $\mathcal{G}^{\mathrm{IP}}$ with one node per partition and edge weights
\begin{equation}
w_{ij}=\big|\{(u,v)\in\mathcal{E}:u\in\mathcal{V}_i,\ v\in\mathcal{V}_j\}\big|,
\qquad i\neq j,
\label{eq:inter_partition_weight}
\end{equation}
at a cost of $\mathcal{O}(|\mathcal{E}|)$ time and
$\mathcal{O}(N+|\mathcal{E}^{\mathrm{IP}}|)$ memory, where
$\mathcal{E}^{\mathrm{IP}}=\{(i,j):w_{ij}>0\}$. To expose this information to the router without using an $N$-dimensional
connectivity vector, we construct a compact structural descriptor for each
partition. Let
$w_i=\sum_{j\neq i}w_{ij}$ be the number of edges leaving partition $i$ and
$\mathbf{p}_i=(w_{ij}/w_i)_{j\neq i}$ their distribution over the other
partitions. Every node $v\in\mathcal{V}_i$ receives the context
\begin{equation}
\boldsymbol{\xi}_v=\phi_{\mathrm{IP}}\big(\mathbf{p}_i,\,w_i,\,
\mathcal{G}_i\big)\in\mathbb{R}^{d_\xi},
\label{eq:ip_structural_context}
\end{equation}
where the fixed map $\phi_{\mathrm{IP}}$ returns log-normalized connectivity, neighboring partition diversity, cross-partition ratio, connectivity entropy,
maximum external connectivity, and weak-connection ratio
(more details in Appendix B.2). This descriptor requires no spectral computation and is shared by all
nodes of a partition. It plays no role in teacher training, since teachers
only ever see $\mathcal{G}_i$, and is reserved instead for the router
(Sec.~\ref{router_training_section}), which uses it to recover the
cross-partition information that no expert was trained on.

\subsubsection{Parallel teacher training}
Each partition now trains its own teacher $T_i$, with parameters
$\Theta_i$ and message passing restricted to $\mathcal{E}_i$,
\begin{equation}
\Theta_i^{*}=\arg\min_{\Theta_i}\
\mathcal{L}_{\mathrm{task}}\big(T_i(\mathcal{G}_i),\mathcal{Q}_i\big)
+\gamma\|\Theta_i\|_2^2,
\label{eq:teacher_objective}
\end{equation}
where $\mathcal{L}_{\mathrm{task}}$ is the task loss on the local targets and
$\gamma$ the weight decay. Teachers exchange neither messages nor
parameters, so all $N$ train in parallel with memory bounded by the largest
partition rather than by $\mathcal{G}$. We use
GraphSAGE~\cite{hamilton2017inductive} and GCN~\cite{kipf2016semi} as
teachers, although GraphDDR is compatible with any message-passing GNN. The trained teachers are then frozen and grouped by the regime labels
already assigned during SRP, giving $\mathcal{I}_k=\{i\in[N]:\kappa_i=k\}$
with $|\mathcal{I}_k|=N_k$ teachers per regime. These regime-wise groups constitute the input to the subsequent
distillation stage.

\subsection{Distill: UCB-Guided Multi-Teacher Distillation}
\label{sec:ucb-distill}
The $N$ partition-local teachers capture complementary knowledge from
structurally diverse regions of web-scale graphs, but retaining all of them
incurs substantial parameter and memory overhead. Since SRP already
organizes these teachers into $K\ll N$ structural regimes, we distill the teachers $\{T_i\}_{i\in\mathcal{I}_k}$
into a single student expert $S_k$. This reduces
the expert pool from $N$ teachers to $K$ compact students while allowing each
student to integrate supervision from structurally related graph regions.
The resulting students form the expert pool used by the subsequent routing
stage.

Given a mini-batch $\mathcal{B}\subseteq\mathcal{Q}_i$ from partition
$i\in\mathcal{I}_k$, both $T_i$ and $S_k$ operate on $\mathcal{G}_i$. The
student learns jointly from task supervision and the teacher's predictions
by minimizing
\begin{align}
\mathcal{L}^{(i,k)}_{\mathrm{KD}}(\mathcal{B})
&=\frac{1}{|\mathcal{B}|}
\sum_{q\in\mathcal{B}}
\mathrm{KL}\big(
\pi_\tau(\mathbf{z}^{T_i}_q)\,\big\|\,
\pi_\tau(\mathbf{z}^{S_k}_q)
\big),
\label{eq:regime_kd_loss}\\
\mathcal{L}^{(i)}_{S_k}(\mathcal{B})
&=\mathcal{L}_{\mathrm{task}}
\big(S_k(\mathcal{G}_i),\mathcal{B}\big)
+\lambda\,\mathcal{L}^{(i,k)}_{\mathrm{KD}}(\mathcal{B}),
\label{eq:student_objective}
\end{align}
where $\pi_\tau(\mathbf{z})=\mathrm{softmax}(\mathbf{z}/\tau)$ denotes the
tempered predictive distribution, $\mathbf{z}^{T_i}_q$ and $\mathbf{z}^{S_k}_q$
denote the teacher and student prediction logits
for target $q$, respectively. $\mathrm{KL}(\cdot\|\cdot)$ denotes the
KL divergence, $\tau>0$ is the temperature, and $\lambda$ controls the
contribution of teacher supervision. This formulation raises two key
questions: \textbf{(1)} \emph{which teacher should supervise the student at each
step}, and \textbf{(2)} \emph{under what conditions can teachers within a regime
provide compatible supervision?} We address these questions in turn.

\subsubsection{Adaptive teacher scheduling with UCB}
Although SRP groups structurally related teachers, their supervision may
still differ in usefulness and redundancy. Uniform teacher selection
overlooks these differences, while aggregating supervision from multiple
teachers can increase computational overhead. We instead treat each teacher
as an arm of a multi-armed bandit and select one per step using
UCB1~\cite{auer2002finite}, which introduces no learned parameters or
validation passes. After one warm-up step with each teacher, step $t$ selects
\begin{equation}
i_t=\arg\max_{i\in\mathcal{I}_k}\ 
\bar{r}_i+\sqrt{\frac{2\ln t}{c_i}},
\label{eq:ucb_teacher_selection}
\end{equation}
where $c_i$ denotes the number of selections of teacher
$i$ and $\bar{r}_i$ its empirical mean normalized reward. The student is then updated using
Eq.~\eqref{eq:student_objective} on a mini-batch
$\mathcal{B}_t\subseteq\mathcal{Q}_{i_t}$. The loss from this update provides
the reward without requiring an additional evaluation,
$r_t=-\mathcal{L}^{(i_t)}_{S_k}(\mathcal{B}_t)$. After normalizing $r_t$
within the regime to $\tilde{r}_t\in[0,1]$, the statistics of the selected
teacher are updated as
\begin{equation}
\bar{r}_{i_t}\leftarrow
\bar{r}_{i_t}
+\frac{\tilde{r}_t-\bar{r}_{i_t}}{c_{i_t}+1},
\qquad
c_{i_t}\leftarrow c_{i_t}+1.
\label{eq:ucb_reward_update}
\end{equation}
The first term in Eq.~\eqref{eq:ucb_teacher_selection} favors teachers with
higher empirical reward, corresponding to supervision that currently yields
a lower student loss, while the exploration bonus promotes continued
sampling of less frequently selected teachers. Thus, all teachers within a
regime can continue contributing supervision during training. Importantly, each update requires a forward pass through only one teacher, so its cost does not grow with $N_k$. Because the student evolves throughout training, the resulting reward process is non-stationary. We therefore use UCB1 as a lightweight adaptive scheduling mechanism, without invoking its classical regret guarantees under stationary rewards.

\subsubsection{Gradient Compatibility within Structural Regimes}
MTKD can degrade when teachers induce conflicting directions~\cite{du2020agree}. For the objective in
Eq.~\eqref{eq:regime_kd_loss}, we show that such conflict can be bounded in
terms of disagreement between the teachers' predictive distributions.
Consider a fixed regime $k$, student parameters $\vartheta_k$, and a shared
probe set $\Omega$ of prediction targets. For each teacher
$i\in\mathcal{I}_k$, let
$
\mathbf{g}_i
=
\nabla_{\vartheta_k}
\mathcal{L}^{(i,k)}_{\mathrm{KD}}(\Omega)
$
denote the distillation gradient it induces. We quantify the predictive
disagreement between teachers $i$ and $j$ as
\begin{equation*}
\delta_{ij}
=
\Bigg(
\frac{1}{|\Omega|}
\sum_{q\in\Omega}
\big\|
\pi_\tau(\mathbf{z}^{T_i}_q)
-
\pi_\tau(\mathbf{z}^{T_j}_q)
\big\|_2^2
\Bigg)^{1/2},
\label{eq:regime_disagreement}
\end{equation*}
and define the maximum disagreement within regime $k$ as
$\Delta_k=\max_{i,j\in\mathcal{I}_k}\delta_{ij}$.
To relate this predictive disagreement to gradient conflict, let $J_{\max}$
denote the largest spectral norm of the student logit Jacobian
$\partial\mathbf{z}^{S_k}_q/\partial\vartheta_k$ over $q\in\Omega$, and let
$G_{\min}=\min_{i\in\mathcal{I}_k}\|\mathbf{g}_i\|_2$, assumed strictly
positive.

\begin{theorem}[Predictive coherence limits gradient conflict]
\label{thm:regime_gradient_compatibility}
Let $\rho_{ij}=1-\cos(\mathbf{g}_i,\mathbf{g}_j)$
denote pairwise gradient conflict, and let
$\rho_k=\max_{i,j\in\mathcal{I}_k}\rho_{ij}$.
Then
\begin{equation}
\rho_k\le\frac{J_{\max}^{2}\,\Delta_k^{2}}
{2\tau^{2}G_{\min}^{2}}.
\label{eq:regime_conflict_bound}
\end{equation}
Moreover, if $\rho_k<1$, then for any weights $\nu_i\ge 0$ with
$\sum_{i\in\mathcal{I}_k}\nu_i=1$,
\begin{equation}
\Big\|\sum_{i\in\mathcal{I}_k}\nu_i\mathbf{g}_i\Big\|_2\ \ge\
\sqrt{1-\rho_k}\,\sum_{i\in\mathcal{I}_k}\nu_i\|\mathbf{g}_i\|_2.
\label{eq:regime_descent_bound}
\end{equation}
\end{theorem}
\noindent\textit{Proof sketch.}
Since
$\nabla_{\mathbf{z}}\mathrm{KL}\big(\mathbf{p}\,\|\,\pi_\tau(\mathbf{z})\big)
=(\pi_\tau(\mathbf{z})-\mathbf{p})/\tau$, the student-dependent term cancels
in $\mathbf{g}_i-\mathbf{g}_j$. Applying the Cauchy--Schwarz inequality then gives
$\|\mathbf{g}_i-\mathbf{g}_j\|_2
\le J_{\max}\delta_{ij}/\tau$.
Eq.~\eqref{eq:regime_conflict_bound} follows from
$1-\cos(\mathbf{a},\mathbf{b})
\le \|\mathbf{a}-\mathbf{b}\|_2^2/
(2\|\mathbf{a}\|_2\|\mathbf{b}\|_2)$.
Eq.~\eqref{eq:regime_descent_bound} follows by expanding the squared norm
and lower-bounding each pairwise cosine by $1-\rho_k$.
The full proof is provided in Appendix~A.

\begin{figure}[t]
\centering
\includegraphics[width=0.70\linewidth]{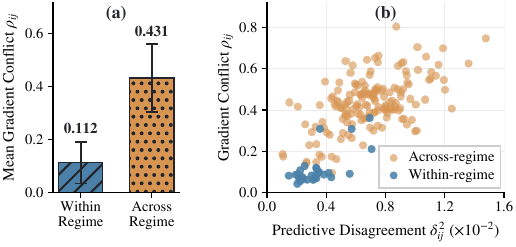}
\caption{Gradient compatibility across SRP regimes on ogbn-papers100M.
(a) Mean gradient conflict $\rho_{ij}$ within and across regimes.
(b) Relationship between predictive disagreement $\delta_{ij}^{2}$
and gradient conflict $\rho_{ij}$, evaluated using a shared probe set ($\Omega$)
and a fixed reference student.}
\label{fig:gradient_conflict}
\end{figure}

Theorem~\ref{thm:regime_gradient_compatibility} provides a measurable
criterion for within-regime supervision compatibility.
Eq.~\eqref{eq:regime_conflict_bound} bounds pairwise gradient conflict by
predictive disagreement, while Eq.~\eqref{eq:regime_descent_bound} shows
that their convex aggregation retains at least a $\sqrt{1-\rho_k}$ fraction
of the weighted gradient magnitude, limiting cancellation. Taking $\nu_i$
as the normalized selection frequency of teacher $i$ connects this bound,
under a first-order approximation with locally fixed student parameters, to
the distillation signal accumulated across consecutive single-teacher
updates. A shared probe set $\Omega$ isolates teacher disagreement from
mini-batch variation. Importantly, the theorem does not assume predictive coherence within SRP
regimes. We test this empirically in Fig.~\ref{fig:gradient_conflict}, where
within-regime teacher pairs exhibit substantially lower gradient conflict
than cross-regime pairs.

\subsection{Route: Inter-Partition-Aware Sparse Routing}
\label{router_training_section}

After \textit{Distill}, each regime is represented by one frozen expert. Two tasks
remain: deciding which expert(s) should process each node, and recovering the
coarse global context lost during \textit{Divide} stage. \textit{Route} addresses both with a sparse MoE router conditioned on the node's own features
and its inter-partition context $\boldsymbol{\xi}_v$ from
Eq.~\eqref{eq:ip_structural_context}. With all experts frozen, Route updates only the router, threshold and task-specific head,
keeping the routing stage lightweight.

We
adopt the learnable-threshold gating of SAGMM~\cite{meena2026self}, which,
unlike fixed top-$k$ routing~\cite{shazeer2017outrageously}, allows the number
of active experts to adapt to each node. However, SAGMM relies on spectral
Laplacian positional encodings (LPE)~\cite{grotschla2024benchmarking}, whose
preprocessing becomes prohibitive at web scale.\footnote{Constructing the
$\boldsymbol{\xi}_v$ takes only 2 seconds on ogbn-papers100M,
whereas computing the LPE takes close to 5 hours.}
We therefore replace it with $\boldsymbol{\xi}_v$, retaining coarse global connectivity at much lower preprocessing cost.
Specifically, the router maps
$\mathbf{x}'_v=[\mathbf{x}_v\,\|\,\boldsymbol{\xi}_v]
\in\mathbb{R}^{d+d_\xi}$ to scores
$\mathbf{a}_v=R(\mathbf{x}'_v)\in\mathbb{R}^{K}$ and independent gates
$\alpha_{v,k}=\sigma(a_{v,k})$, where $\sigma$ denotes the sigmoid. Each
expert has a learnable threshold $\beta_k=\sigma(b_k)$, and node $v$
activates
\begin{equation}
\mathcal{A}_v=\{k:m_{v,k}=1\},\quad
m_{v,k}=
\mathrm{sign}\big(\mathrm{ReLU}(\alpha_{v,k}-\beta_k)\big).
\label{eq:router_mask}
\end{equation}
If $\mathcal{A}_v=\varnothing$, we activate the expert with the largest gate
value. The resulting representation is
\begin{equation}
\mathbf{h}_v=
\sum_{k\in\mathcal{A}_v}
\alpha_{v,k}\mathbf{h}^{S_k}_v,
\qquad
\hat{\mathbf{y}}_v=f_\theta(\mathbf{h}_v).
\label{eq:routed_representation}
\end{equation}
For link prediction, nodes $u$ and $v$ in a candidate pair $(u,v)$ are routed
independently and may activate different expert subsets. Their routed
representations $\mathbf{h}_u$ and $\mathbf{h}_v$ are then jointly processed
by the task-specific link decoder.

Notably, the mask ($m_{v,k}$) in Eq.~\eqref{eq:router_mask} is non-differentiable,
so we use a straight-through estimator: the forward pass applies the hard
mask, and the backward pass differentiates $\mathrm{ReLU}(\alpha_{v,k}-\beta_k)$
in its place. The router, the thresholds, and $f_\theta$ are thus learned end
to end from the task loss on a router-training graph
$\mathcal{G}_r=(\mathcal{V}_r,\mathcal{E}_r)$, sampled at random from the
training graph with $|\mathcal{V}_r|\approx|\mathcal{V}|/N$, on which the
frozen experts are evaluated. After training, only the $K$ students, $R$, and
$f_\theta$ are kept. At inference, the router scores all $K$ experts, but
$S_k$ runs only for nodes with $k\in\mathcal{A}_v$, so expert computation
scales with $|\mathcal{A}_v|$ rather than $K$.
\begin{algorithm}[t]
\caption{GraphDDR Training}
\label{alg:graphddr}
\begin{algorithmic}[1]
\REQUIRE Graph $\mathcal{G}$, features $\mathbf{X}$, training targets
$\mathcal{Q}$, partitions $N$, overpartitioning factor $\eta$
\ENSURE Student experts $\{S_k\}_{k=1}^{K}$, router $R$, $\{\beta_k\}_{k=1}^{K}$, task head $f_\theta$

\STATE \textbf{Divide:} Apply SRP to obtain
$\{(\mathcal{G}_i,\kappa_i)\}_{i=1}^{N}$ and $K$ structural regimes
(Eqs.~\eqref{eq:srp_descriptor}
and~\eqref{eq:regime_allocation})
\STATE Construct $\mathcal{G}^{\mathrm{IP}}$ and
$\{\boldsymbol{\xi}_v\}_{v\in\mathcal{V}}$
(Eqs.~\eqref{eq:inter_partition_weight},~\eqref{eq:ip_structural_context})
\FORALL{$i\in[N]$ \textbf{in parallel}}
    \STATE Train $T_i$ on $\mathcal{G}_i$ using
    Eq.~\eqref{eq:teacher_objective}, then freeze $T_i$
\ENDFOR

\STATE \textbf{Distill:}
\FORALL{$k\in[K]$ \textbf{in parallel}}
    \STATE Initialize $S_k$ with one update from each
    $i\in\mathcal{I}_k$
    \FOR{$t=|\mathcal{I}_k|+1$ \TO $t_{\max}$}
        \STATE Select $i_t$ by Eq.~\eqref{eq:ucb_teacher_selection} and sample
        $\mathcal{B}_t\subseteq\mathcal{Q}_{i_t}$
        \STATE Update $S_k$ by Eq.~\eqref{eq:student_objective} and update
        the UCB statistics by Eq.~\eqref{eq:ucb_reward_update}
    \ENDFOR
    \STATE Freeze $S_k$
\ENDFOR

\STATE \textbf{Route:} Train $R$, threshold $\{\beta_k\}_{k=1}^{K}$, and $f_\theta$
on $\mathcal{G}_r$ with frozen experts
(Eqs.~\eqref{eq:router_mask},~\eqref{eq:routed_representation})
\RETURN $\{S_k\}_{k=1}^{K}$, $R$,
$\{\beta_k\}_{k=1}^{K}$, $f_\theta$
\end{algorithmic}
\end{algorithm}

\begin{figure}[t]
\centering
\includegraphics[width=0.70\linewidth]{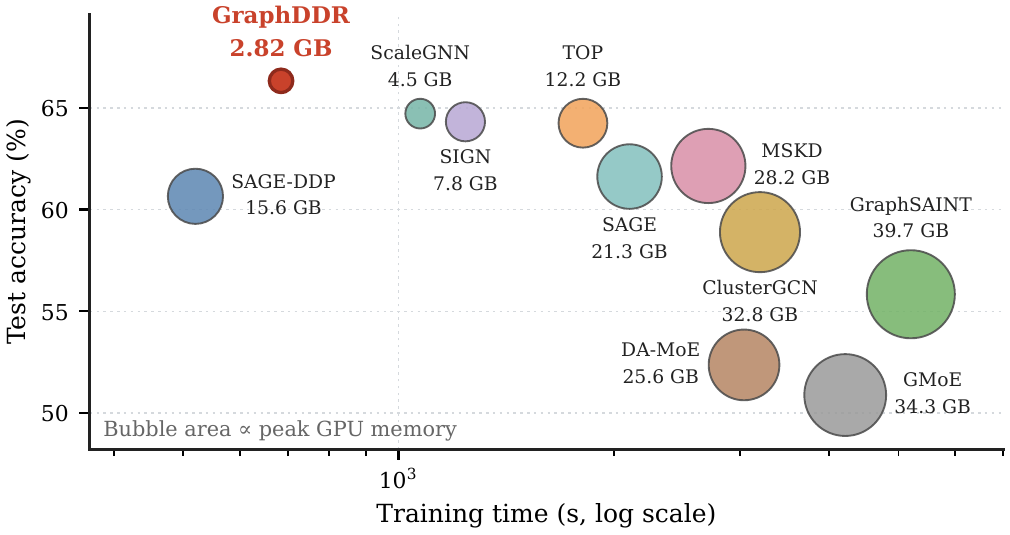}

\caption{Accuracy-efficiency trade-off on ogbn-papers100M.}
\label{fig:accuracy_tradeoff}
\end{figure}

\begin{table}[t]
\centering
\caption{Statistics of the node classification and link prediction 
datasets used in our evaluation.}
\label{tab:dataset_stats}
\setlength{\tabcolsep}{3pt}
\renewcommand{\arraystretch}{1.08}
\small
\resizebox{\columnwidth}{!}{%
\begin{tabular}{lrrccll}
\toprule
\textbf{Dataset}
& \textbf{\#Nodes}
& \textbf{\#Edges}
& \textbf{\#Feat.}
& \textbf{\#Cls.}
& \textbf{Train/Val/Test}
& \textbf{Description} \\
\midrule
\multicolumn{7}{l}{\textit{Node Classification}} \\
\addlinespace[1pt]
ogbn-products
& 2,449,029 & 61,859,140 & 100 & 47
& 196,615/39,323/2,213,091 & Product co-purchase \\
ogbn-papers100M
& 111,059,956 & 1,615,685,872 & 128 & 172
& 1,207,179/125,265/214,338 & Citation network \\
IGB-Large
& 100,000,000 & 1,223,571,364 & 1,024 & 19
& 60/20/20\% & Citation network \\
IGB-HOM
& 269,346,174 & 3,995,777,033 & 1,024 & 19
& 60/20/20\% & Citation network \\
\midrule
\multicolumn{7}{l}{\textit{Link Prediction}} \\
\addlinespace[1pt]
ogbl-collab
& 235,868 & 1,285,465 & 128 & --
& 92/4/4\% & Author collaboration \\
ogbl-ppa
& 576,289 & 30,326,273 & 58 & --
& 70/20/10\% & Protein association \\
ogbl-vessel
& 3,538,495 & 5,345,897 & 3 & --
& 80/10/10\% & Brain vasculature \\
ogbl-citation2
& 2,927,963 & 30,561,187 & 128 & --
& 98/1/1\% & Citation network \\
\bottomrule
\end{tabular}%
}
\end{table}
\section{Experiments}
\paragraph{Datasets.}
We evaluate node classification on ogbn-products, ogbn-papers100M,
IGB-Large, and IGB-HOM~\cite{hu2020ogb,Khatua_2023}, and link prediction
on ogbl-collab, ogbl-ppa, ogbl-vessel, and ogbl-citation2~\cite{hu2020ogb}.

\paragraph{Baselines.}
Baselines include standard GNNs (SAGE and SAGE-DDP), MoE and
distillation methods (GMoE~\cite{wang2023gmoe},
DA-MoE~\cite{yao2025moe}, and MSKD~\cite{zhang2022multi}),
and scalable GNNs (ClusterGCN~\cite{chiang2019cluster},
GraphSAINT~\cite{zeng2019graphsaint}, SIGN~\cite{frasca2020sign},
TOP~\cite{shi2025accurate}, and ScaleGNN~\cite{li2026scalegnn}).
GraphDDR uses GraphSAGE for its teachers and student experts.
TOP and ScaleGNN are evaluated only on node classification because their
released implementations do not support link prediction.

\paragraph{Experimental Settings.}
We implement GraphDDR using DGL~\cite{wang2020deepgraphlibrarygraphcentric}
and follow official dataset splits and evaluation protocols.
Baselines use recommended configurations where available, with
GMoE and DA-MoE matched to GraphDDR in expert count.
Results are averaged over 10 independent runs and reported
as mean $\pm$ standard deviation, with improvements expressed
relative to the compared baseline.
Experiments are conducted on servers with 512 GB RAM and
four NVIDIA A40 GPUs (48 GB each).
Efficiency comparisons use matched GPU resources and report
end-to-end wall-clock time, including preprocessing and training,
and peak per-GPU memory.
Parallel teacher training and student distillation are measured
by elapsed wall-clock time.
Further implementation details and GCN-backbone results
are provided in Appendix~B.

\begin{table*}[!t]
\centering
\caption{Node classification accuracy (\%). OOM indicates 
out-of-memory. SAGE-DDP uses distributed data parallel training.}
\label{tab:nc_results}
\setlength{\tabcolsep}{3pt}
\renewcommand{\arraystretch}{1.05}
\small
\resizebox{\textwidth}{!}{%
\begin{tabular}{@{}llcccc@{}}
\toprule
\textbf{Type}
& \textbf{Method}
& \textbf{ogbn-products}
& \textbf{ogbn-papers100M}
& \textbf{IGB-Large}
& \textbf{IGB-HOM} \\
\midrule

\multirow{2}{*}{\textit{Standard GNN}}
& SAGE
& $75.72_{\pm0.56}$ & $61.62_{\pm0.51}$
& $58.98_{\pm0.86}$ & $61.24_{\pm0.05}$ \\
& SAGE-DDP
& $74.54_{\pm0.44}$ & $60.65_{\pm1.02}$
& $61.86_{\pm0.02}$ & $60.80_{\pm0.15}$ \\

\midrule

\multirow{3}{*}{\textit{MoE / Distillation}}
& GMoE
& $72.51_{\pm0.01}$ & $50.89_{\pm1.84}$
& $59.10_{\pm0.01}$ & {\color{gray}\textit{OOM}} \\
& DA-MoE
& $77.38_{\pm0.20}$ & $52.37_{\pm0.15}$
& $62.22_{\pm0.02}$ & {\color{gray}\textit{OOM}} \\
& MSKD
& $77.96_{\pm0.10}$ & $62.14_{\pm0.23}$
& $59.93_{\pm0.87}$ & $54.62_{\pm1.13}$ \\

\midrule

\multirow{5}{*}{\textit{Scalable GNNs}}
& ClusterGCN
& $78.68_{\pm0.48}$ & $58.89_{\pm0.36}$
& {\color{gray}\textit{OOM}} & {\color{gray}\textit{OOM}} \\
& GraphSAINT
& $75.80_{\pm0.46}$ & $55.84_{\pm0.45}$
& {\color{gray}\textit{OOM}} & {\color{gray}\textit{OOM}} \\
& SIGN
& $\mathbf{80.65}_{\pm\mathbf{0.10}}$
& $64.31_{\pm0.82}$ & $61.57_{\pm1.30}$
& {\color{gray}\textit{OOM}} \\
& TOP
& $76.24_{\pm0.39}$ & $64.24_{\pm0.30}$
& $62.28_{\pm0.12}$ & $58.42_{\pm0.86}$ \\
& ScaleGNN
& $77.46_{\pm0.98}$ & $64.71_{\pm0.14}$
& $61.81_{\pm0.28}$ & $62.18_{\pm0.48}$ \\

\midrule

\textit{\textbf{Ours}}
& \textbf{GraphDDR}
& $79.14_{\pm0.22}$
& $\mathbf{66.32}_{\pm\mathbf{0.19}}$
& $\mathbf{64.85}_{\pm\mathbf{0.31}}$
& $\mathbf{63.95}_{\pm\mathbf{0.11}}$ \\

\bottomrule
\end{tabular}%
}
\end{table*}

\begin{table*}[!t]
\centering
\caption{Link prediction results. Metrics are Hits@50 (collab), Hits@100 (ppa), ROC-AUC (vessel), and MRR (citation2).}
\setlength{\tabcolsep}{5pt}
\begin{tabular}{llcccc}
\toprule
\textbf{Type}
& \textbf{Method}
& \textbf{ogbl-collab}
& \textbf{ogbl-ppa} 
& \textbf{ogbl-vessel} 
& \textbf{ogbl-citation2} \\  
\midrule
\multirow{2}{*}{\textit{Standard GNN}}
& SAGE 
& $48.10_{\pm 0.81}$
& $16.55_{\pm 2.40}$ 
& $46.66_{\pm 0.25}$ 
& $0.81_{\pm 0.02}$  \\
& SAGE-DDP
& $44.08_{\pm 2.19}$ 
& $14.16_{\pm 2.27}$
& $45.79_{\pm 0.02}$  
& $0.81_{\pm 0.01}$\\
\midrule
\multirow{3}{*}{\textit{MoE / Distillation}}
& GMoE 
& $39.61_{\pm 2.59}$ 
& $10.92_{\pm 5.33}$ 
& $44.92_{\pm 1.33}$ 
& {\color{gray}\textit{OOM}} \\
& DA-MoE 
& $47.64_{\pm 3.77}$ 
& $13.44_{\pm 1.32}$ 
& $49.44_{\pm 1.02}$  
& {\color{gray}\textit{OOM}} \\
& MSKD 
& $46.79_{\pm 0.76}$ 
& $18.90_{\pm 2.56}$ 
& $47.87_{\pm 1.85}$ 
& $0.82_{\pm 0.01}$  \\
\midrule
\multirow{3}{*}{\textit{Scalable GNNs}}
& ClusterGCN 
& $36.95_{\pm 1.40}$ 
& $10.45_{\pm 0.04}$ 
& $46.68_{\pm 0.05}$ 
& $0.66_{\pm 0.01}$ \\
& GraphSAINT 
& $45.02_{\pm 0.48}$
& $12.88_{\pm 0.28}$ 
& $51.30_{\pm 2.16}$ 
& $0.76_{\pm 0.01}$ \\
& SIGN 
& $43.98_{\pm 0.19}$ 
& $\textbf{21.63}_{\pm \textbf{0.22}}$ 
& $45.15_{\pm 0.17}$ 
& $0.82_{\pm 0.01}$  \\
\midrule
\textit{\textbf{Ours}}
& \textbf{GraphDDR} 
& $\textbf{50.34}_{\pm\textbf{0.25}}$ 
& $20.92_{\pm1.05}$ 
& $\textbf{67.61}_{\pm\textbf{1.74}}$ 
& $\textbf{0.85}_{\pm\textbf{0.01}}$ \\
\bottomrule
\end{tabular}

\label{tab:lp_results}
\end{table*}

\subsection{Performance Evaluation}

\paragraph{Node Classification.}
GraphDDR consistently outperforms on 3 out of 4 datasets, achieving highest accuracy on ogbn-papers100M, IGB-Large, and IGB-HOM, with relative improvements of $2.5\%$ to $4.1\%$ over the strongest baselines (Table~\ref{tab:nc_results}). The leading alternatives
on these datasets are TOP and ScaleGNN, so the gains persist against
methods designed specifically for scalable graph learning.
Despite using the same number of experts, GMoE and DA-MoE consistently underperform GraphDDR, suggesting that effective specialization, knowledge consolidation, and adaptive routing are more consequential than expert count alone.
On IGB-HOM, GraphDDR achieves the highest accuracy while five
baselines exhaust memory under the same evaluated configurations.
\paragraph{Link Prediction.}
GraphDDR also demonstrates strong performance on link prediction,
outperforming the strongest baselines on three of four datasets
(Table~\ref{tab:lp_results}). It achieves relative improvements of
$4.7\%$ on ogbl-collab and $3.7\%$ on ogbl-citation2, with a
particularly substantial gain of $31.8\%$ on ogbl-vessel.
This pronounced improvement suggests that structure-aware
specialization can be especially beneficial for graphs with
complex local connectivity patterns, highlighting the value
of preserving structural information during expert learning.
\begin{table}[t]
\centering
\caption{End-to-end training time and peak per-GPU memory usage,
including method-specific preprocessing and all training stages.
Parallel teacher training and student distillation are
measured using elapsed wall-clock time.}
\setlength{\tabcolsep}{5pt}
\renewcommand{\arraystretch}{1.0}
\begin{tabular}{@{}llrr@{}}
\toprule
\textbf{Dataset} & \textbf{Method} & \textbf{Time (s)} & \textbf{Peak Mem. (GB)} \\
\midrule

\multicolumn{4}{l}{\textit{Node Classification}} \\
\addlinespace[1pt]
\multirow{3}{*}{ogbn-papers100M}
    & SAGE              & 2103            & 21.33          \\
    & ScaleGNN          & 1072             & 4.52             \\
    & \textbf{GraphDDR} & \textbf{685}   & \textbf{2.82}  \\
\cmidrule[0.3pt](lr){1-4}
\multirow{3}{*}{IGB-Large}
    & SAGE              & 3084           & 8.12           \\
    & ScaleGNN          & 2655             & 4.75             \\
    & \textbf{GraphDDR} & \textbf{1794}  & \textbf{4.18}  \\

\midrule[\heavyrulewidth]

\multicolumn{4}{l}{\textit{Link Prediction}} \\
\addlinespace[1pt]
\multirow{3}{*}{ogbl-ppa}
    & SAGE              & 4051           & 10.16 \\
    & \textbf{GraphDDR} & \textbf{3352}  & \textbf{4.97}        \\
\cmidrule[0.3pt](lr){1-4}
\multirow{3}{*}{ogbl-vessel}
    & SAGE              & 5479           & 33.23          \\
    & \textbf{GraphDDR} & \textbf{328}  & \textbf{9.30} \\
\bottomrule
\end{tabular}
\label{tab:efficiency}
\end{table}

\begin{table}[t]
\centering
\caption{Two-phase incremental expert expansion on ogbn-papers100M, evaluated on a common held-out test set.}

\begin{tabular}{@{}lcccc@{}}
\toprule
\textbf{Expert Pool} &
\textbf{Years} &
\textbf{\# Teachers} &
\textbf{\# Experts} &
\textbf{Acc. (\%)} \\
\midrule
Phase 1 & $\leq$2015 & 16 & 4 & $\textbf{59.45}_{\pm\textbf{0.74}}$  \\
Phase 2 & 2016--17 & 4 & 2 & $\textbf{57.53}_{\pm\textbf{0.33}}$  \\
\textbf{Phase 1+2} & $\leq$2017 & 20 & 6 & $\textbf{64.72}_{\pm\textbf{1.03}}$ \\
\bottomrule
\end{tabular}

\label{tab:incremental}
\end{table}

\subsection{Efficiency and Scalability Analysis}
\paragraph{End-to-End Efficiency.}
Table~\ref{tab:efficiency} shows that GraphDDR simultaneously
improves predictive accuracy and computational efficiency.
On ogbn-papers100M, GraphDDR outperforms ScaleGNN by $2.5\%$
in accuracy while reducing end-to-end training time by $36.1\%$
and peak GPU memory by $37.6\%$. Compared with SAGE, it
achieves a $3.1\times$ speedup with $86.8\%$ lower memory.
To further examine these gains, we profile the complete pipeline
with $N=20$ teachers and $K=6$ distilled experts.
Of the total 685 seconds, CPU-based SRP requires 478 seconds,
while teacher training, distillation, and router training take
81, 95, and 31 seconds, respectively. Thus, all GPU-based
learning stages collectively require only 207 seconds, with
a peak memory footprint of 2.82 GB. Despite the additional
stages, GraphDDR maintains a favorable accuracy-efficiency
tradeoff, further illustrated in
Figure~\ref{fig:accuracy_tradeoff} for ogbn-papers100M.

For link prediction, GraphDDR reduces training time by
$17.3\%$ and $94.0\%$, and peak memory by $51.1\%$
and $72.0\%$ on ogbl-ppa and ogbl-vessel, respectively,
compared with SAGE. These results highlight GraphDDR's
ability to scale specialized graph learning while accounting
for the complete training pipeline. 
\paragraph{Incremental Expert Expansion.}
Real-world graphs continuously evolve, making frequent retraining
of large-scale GNNs computationally prohibitive.
GraphDDR enables incremental expansion by incorporating new experts
without retraining existing ones. On ogbn-papers100M, we initially
distill 16 teachers trained on papers through 2015 into four experts,
then add two experts trained on papers from 2016 and 2017,
keeping the original experts frozen and updating only the router.
As shown in Table~\ref{tab:incremental}, the expanded pool
improves accuracy by $8.9\%$ and $12.5\%$ over the individual
pools, respectively, reaching $64.72\%$, within $2.4\%$ of
standard GraphDDR. These results suggest that knowledge learned
across different periods can be effectively combined, highlighting
the practicality of incremental expert expansion for real-world large graphs.

\begin{table}[t]
\centering
\caption{GraphDDR ablations. $(-)$ removes a component and $(+)$ replaces it with an alternative.}
\setlength{\tabcolsep}{3pt}
\begin{tabular}{@{}lccc@{}}
\toprule
\textbf{Variant}
& \textbf{ogbn-products}
& \textbf{ogbn-papers100M}
& \textbf{ogbl-ppa} \\
\midrule

\textbf{GraphDDR}
& $\mathbf{79.14}_{\pm 0.22}$
& $\mathbf{66.32}_{\pm 0.19}$
& $\mathbf{20.92}_{\pm 1.05}$ \\

\midrule
\multicolumn{4}{@{}l}{\textit{Partitioning (RQ1)}} \\
$(+)$ RP
& $77.14_{\pm 0.32}$
& $62.10_{\pm 0.16}$
& $16.82_{\pm 0.29}$ \\
$(+)$ METIS
& $68.91_{\pm 0.22}$
& $61.01_{\pm 0.18}$
& $10.29_{\pm 0.20}$ \\

\midrule
\multicolumn{4}{@{}l}{\textit{Distillation (RQ2)}} \\
$(-)$ Distillation
& $75.67_{\pm 0.26}$
& $58.23_{\pm 0.24}$
& $13.59_{\pm 0.44}$ \\
$(-)$ UCB
& $77.69_{\pm 0.09}$
& $60.13_{\pm 0.08}$
& $15.55_{\pm 0.80}$ \\
$(+)$ MSKD
& $78.27_{\pm 0.21}$
& $60.32_{\pm 0.20}$
& $16.07_{\pm 1.86}$ \\

\midrule
\multicolumn{4}{@{}l}{\textit{Routing (RQ3)}} \\
$(-)$ Routing
& $75.61_{\pm 0.01}$
& $58.82_{\pm 0.52}$
& $10.52_{\pm 0.62}$ \\
$(-)$ IP Graph
& $77.94_{\pm 0.20}$
& $59.82_{\pm 0.21}$
& $11.66_{\pm 1.15}$ \\
$(+)$ LPE
& $78.66_{\pm 0.35}$
& $59.90_{\pm 0.84}$
& $11.51_{\pm 1.82}$ \\

\bottomrule
\end{tabular}

\label{ablation-graphddr}
\end{table}

\subsection{Ablation Studies}


We structure the ablation studies (Table~\ref{ablation-graphddr}) around three key questions to assess the contributions of GraphDDR's core components.

\noindent\textbf{(RQ1)} \emph{Does structure-regime partitioning improve GNN specialization?}
We replace SRP with random partitioning ($(+) $ RP) or
METIS ($(+) $ METIS), keeping the remaining pipeline unchanged.
$(+)$ RP reduces performance by $6.4\%$ on ogbn-papers100M
and $19.6\%$ on ogbl-ppa, consistent with its substantial
edge loss (Table~\ref{tab:partitioning}) that limits
neighborhood information available to teachers.
Despite preserving more edges, $(+)$ METIS performs even worse,
potentially due to the label-distribution bias associated
with graph clustering~\cite{chiang2019cluster}.
These results suggest that edge preservation alone is
insufficient for effective specialization, highlighting
the importance of SRP's joint consideration of structural
homogeneity and locality.

\noindent\textbf{(RQ2)} \emph{Does adaptive multi-teacher distillation improve expert learning?}
We consider three variants. $(-)$ Distillation uses the
original teachers directly as experts, $(-)$ UCB replaces
UCB-guided teacher selection with random selection, and
$(+)$ MSKD adopts attention-weighted sequential teacher
selection~\cite{zhang2022multi}.
Removing distillation reduces performance by $12.2\%$ on
ogbn-papers100M and $35.0\%$ on ogbl-ppa, highlighting
the importance of knowledge consolidation beyond model
compression. Replacing UCB with random selection leads
to drops of $9.3\%$ and $25.7\%$ on the same datasets,
while $(+)$ MSKD consistently underperforms GraphDDR. 
UCB also attains lower cumulative regret than random selection (Appendix~B.6), concentrating supervision on informative teachers.
These findings suggest that adaptive teacher selection
is crucial for consolidating complementary knowledge
into effective specialized experts.
\\
\noindent\textbf{(RQ3)} \emph{Does inter-partition-aware routing improve expert integration?}
We examine the contribution of routing by distilling all teachers
into a single student ($(-)$ Routing), removing inter-partition
connectivity ($(-)$ IP Graph), or replacing it with Laplacian
positional encodings ($(+)$ LPE)~\cite{meena2026self}.
On ogbl-ppa, these variants reduce performance by $49.7\%$,
$44.3\%$, and $45.0\%$, respectively, with similar trends
on ogbn-papers100M. Notably, removing inter-partition
connectivity causes nearly as much degradation as eliminating
routing entirely, despite retaining multiple specialized experts.
This highlights the importance of global connectivity-aware expert
selection rather than merely maintaining an expert pool.

\section{Conclusions}
We presented GraphDDR, a scalable graph learning framework
that integrates structure-regime partitioning, UCB-guided
multi-teacher distillation, and inter-partition-aware sparse routing.
Experiments across node classification and link prediction
show that GraphDDR achieves superior predictive performance
while reducing end-to-end training time and peak GPU memory
requirements. Its modular design further supports incremental
expert expansion without retraining existing models, offering
a practical approach to learning on real-world large-scale graphs.

\bibliographystyle{unsrtnat}
\bibliography{references}

@inproceedings{velivckovic2018graph,
  title     = {Graph Attention Networks},
  author    = {Veli{\v{c}}kovi{\'c}, Petar and Cucurull, Guillem and Casanova, Arantxa and Romero, Adriana and Li{\`o}, Pietro and Bengio, Yoshua},
  booktitle = {International Conference on Learning Representations},
  year      = {2018},
  publisher = {OpenReview.net},
  address   = {Vancouver, BC, Canada},
  numpages  = {12}
}

@inproceedings{hamilton2017inductive,
  title={Inductive Representation Learning on Large Graphs},
  author={Hamilton, William and Ying, Rex and Leskovec, Jure},
  booktitle={NeurIPS},
  year={2017},
  publisher = {Curran Associates Inc.},
    address = {Red Hook, NY, USA},
    pages = {1025–1035},
numpages = {11},
}

@inproceedings{wang2023gmoe,
  title     = {Graph Mixture of Experts: Learning on Large-Scale Graphs with Explicit Diversity Modeling},
  author    = {Wang, Haotao and Jiang, Ziyu and You, Yuning and Han, Yan and Liu, Gaowen and Srinivasa, Jayanth and Kompella, Ramana and Wang, Zhangyang},
  booktitle = {Advances in Neural Information Processing Systems},
  year      = {2023},
  publisher = {Curran Associates, Inc.},
  address   = {Red Hook, NY, USA},
  location  = {New Orleans, LA, USA},
  pages     = {50825--50837}
}

@inproceedings{hu2020ogb,
  title     = {Open Graph Benchmark},
  author    = {Hu, Weihua and Fey, Matthias and Zitnik, Marinka and Dong, Yuxiao and Ren, Hongyu and Liu, Bowen and Catasta, Michele and Leskovec, Jure},
  booktitle = {Advances in Neural Information Processing Systems},
  year      = {2020},
  publisher = {Curran Associates, Inc.},
  address   = {Red Hook, NY, USA},
  numpages  = {16}
}

@inproceedings{zheng2020distdgl,
  title     = {DistDGL: Distributed Graph Neural Network Training for Billion-Scale Graphs},
  author    = {Zheng, Da and Ma, Chao and Wang, Minjie and Zhou, Jinjing and Su, Qidong and Song, Xiang and Gan, Quan and Zhang, Zheng and Karypis, George},
  booktitle = {Proceedings of the IEEE/ACM 10th Workshop on Irregular Applications: Architectures and Algorithms (IA3)},
  year      = {2020},
  pages     = {36--44},
  publisher = {Association for Computing Machinery},
  address   = {New York, NY, USA}
}

@article{lerer2019pytorch,
  title={Pytorch-biggraph: A large scale graph embedding system},
  author={Lerer, Adam and Wu, Ledell and Shen, Jiajun and Lacroix, Timothee and Wehrstedt, Luca and Bose, Abhijit and Peysakhovich, Alex},
  journal={Proceedings of Machine Learning and Systems},
  volume={1},
  pages={120--131},
  year={2019}
}

@misc{alon2020bottleneck,
      title={On the Bottleneck of Graph Neural Networks and its Practical Implications}, 
      author={Uri Alon and Eran Yahav},
      year={2021},
      eprint={2006.05205},
      archivePrefix={arXiv},
      primaryClass={cs.LG},
      url={https://arxiv.org/abs/2006.05205}, 
}

@article{xu2018powerful,
  title    = {How Powerful Are Graph Neural Networks?},
  author   = {Xu, Keyulu and Hu, Weihua and Leskovec, Jure and Jegelka, Stefanie},
  journal  = {arXiv preprint arXiv:1810.00826},
  year     = {2018},
  volume   = {abs/1810.00826},
  numpages = {17}
}

@article{zeng2019graphsaint,
  title    = {GraphSAINT: Graph Sampling Based Inductive Learning Method},
  author   = {Zeng, Hanqing and Zhou, Hongkuan and Srivastava, Ajitesh and Kannan, Rajgopal and Prasanna, Viktor},
  journal  = {arXiv preprint arXiv:1907.04931},
  year     = {2019},
  volume   = {abs/1907.04931},
  numpages = {13}
}

@misc{hinton2015distilling,
      title={Distilling the Knowledge in a Neural Network}, 
      author={Geoffrey Hinton and Oriol Vinyals and Jeff Dean},
      year={2015},
      eprint={1503.02531},
      archivePrefix={arXiv},
      primaryClass={stat.ML},
      url={https://arxiv.org/abs/1503.02531}, 
}

@article{chen2018fastgcn,
  title    = {FastGCN: Fast Learning with Graph Convolutional Networks via Importance Sampling},
  author   = {Chen, Jie and Ma, Tengfei and Xiao, Cao},
  journal  = {arXiv preprint arXiv:1801.10247},
  year     = {2018},
  volume   = {abs/1801.10247},
  numpages = {15}
}

@article{ma2024mixture,
  title={Mixture of link predictors on graphs},
  author={Ma, Li and Han, Haoyu and Li, Juanhui and Shomer, Harry and Liu, Hui and Gao, Xiaofeng and Tang, Jiliang},
  journal={Advances in Neural Information Processing Systems},
  volume={37},
  pages={16043--16070},
  year={2024}
}

@misc{kipf2016semi,
      title={Semi-Supervised Classification with Graph Convolutional Networks}, 
      author={Thomas N. Kipf and Max Welling},
      year={2017},
      eprint={1609.02907},
      archivePrefix={arXiv},
      primaryClass={cs.LG},
      url={https://arxiv.org/abs/1609.02907}, 
}

@article{karypis1998fast,
  title={A fast and high quality multilevel scheme for partitioning irregular graphs},
  author={Karypis, George and Kumar, Vipin},
  journal={SIAM Journal on scientific Computing},
  volume={20},
  number={1},
  pages={359--392},
  year={1998},
  publisher={SIAM}
}

@misc{rumiantsev2024graph,
      title={Graph Knowledge Distillation to Mixture of Experts}, 
      author={Pavel Rumiantsev and Mark Coates},
      year={2024},
      eprint={2406.11919},
      archivePrefix={arXiv},
      primaryClass={cs.LG},
      url={https://arxiv.org/abs/2406.11919}, 
}

@article{shazeer2017outrageously,
  title    = {Outrageously Large Neural Networks: The Sparsely-Gated Mixture-of-Experts Layer},
  author   = {Shazeer, Noam and Mirhoseini, Azalia and Maziarz, Krzysztof and Davis, Andy and Le, Quoc and Hinton, Geoffrey and Dean, Jeff},
  journal  = {arXiv preprint arXiv:1701.06538},
  year     = {2017},
  volume   = {abs/1701.06538},
  numpages = {19}
}

@misc{dalili2025model,
      title={Model Merging via Multi-Teacher Knowledge Distillation}, 
      author={Seyed Arshan Dalili and Mehrdad Mahdavi},
      year={2025},
      eprint={2512.21288},
      archivePrefix={arXiv},
      primaryClass={cs.LG},
      url={https://arxiv.org/abs/2512.21288}, 
}

@inproceedings{chiang2019cluster,
author = {Chiang, Wei-Lin and Liu, Xuanqing and Si, Si and Li, Yang and Bengio, Samy and Hsieh, Cho-Jui},
title = {Cluster-GCN: An Efficient Algorithm for Training Deep and Large Graph Convolutional Networks},
year = {2019},
isbn = {9781450362016},
publisher = {Association for Computing Machinery},
address = {New York, NY, USA},
url = {https://doi.org/10.1145/3292500.3330925},
doi = {10.1145/3292500.3330925},
booktitle = {Proceedings of the 25th ACM SIGKDD International Conference on Knowledge Discovery \& Data Mining},
pages = {257–266},
numpages = {10},
location = {Anchorage, AK, USA},
series = {KDD '19}
}

@inproceedings{zhang2022multi,
  title={Multi-scale distillation from multiple graph neural networks},
  author={Zhang, Chunhai and Liu, Jie and Dang, Kai and Zhang, Wenzheng},
  booktitle={Proceedings of the AAAI Conference on Artificial Intelligence},
  volume={36},
  pages={4337--4344},
  year={2022},
  publisher = {AAAI Press},
  address   = {Virtual}
}

@inproceedings{huo2023t2,
  title={T2-gnn: Graph neural networks for graphs with incomplete features and structure via teacher-student distillation},
  author={Huo, Cuiying and Jin, Di and Li, Yawen and He, Dongxiao and Yang, Yu-Bin and Wu, Lingfei},
  booktitle={Proceedings of the AAAI Conference on Artificial Intelligence},
  volume={37},
  pages={4339--4346},
  publisher = {AAAI Press},
  address={Washington, USA},
  year={2023}
}

@inproceedings{guo2023boosting,
  title={Boosting graph neural networks via adaptive knowledge distillation},
  author={Guo, Zhichun and Zhang, Chunhui and Fan, Yujie and Tian, Yijun and Zhang, Chuxu and Chawla, Nitesh V},
  booktitle={Proceedings of the AAAI conference on artificial intelligence},
  volume={37},
  pages={7793--7801},
  year={2023},
  publisher={AAAI Press},
  address={Washington, USA}
}

@article{tian2025knowledge,
  title={Knowledge distillation on graphs: A survey},
  author={Tian, Yijun and Pei, Shichao and Zhang, Xiangliang and Zhang, Chuxu and Chawla, Nitesh V},
  journal={ACM Computing Surveys},
  volume={57},
  number={8},
  pages={1--16},
  year={2025},
  publisher={ACM New York, NY}
}

@inproceedings{meena2026self,
  title={Self-adaptive graph mixture of models},
  author={Meena, Mohit and Punjabi, Yash and Sharma, Vishal and Chandran, Mahesh and others},
  booktitle={Proceedings of the AAAI Conference on Artificial Intelligence},
  volume={40},
  pages={24344--24352},
  year={2026},
  address   = {Singapore},
  publisher = {AAAI Press},
}

@inproceedings{wu2022kdga,
  title     = {Knowledge Distillation Improves Graph Structure Augmentation for Graph Neural Networks},
  author    = {Wu, Lirong and Lin, Haitao and Huang, Yufei and Li, Stan Z.},
  booktitle = {Advances in Neural Information Processing Systems},
  year      = {2022},
  publisher = {Curran Associates, Inc.},
  address   = {Red Hook, NY, USA},
  numpages  = {1}
}

@inproceedings{yan2020tinygnn,
  title     = {TinyGNN: Learning Efficient Graph Neural Networks},
  author    = {Yan, Bencheng and Wang, Chaokun and Guo, Gaoyang and Lou, Yunkai},
  booktitle = {Proceedings of the 26th ACM SIGKDD Conference on Knowledge Discovery and Data Mining},
  year      = {2020},
  publisher = {Association for Computing Machinery},
  address   = {New York, NY, USA},
  location  = {San Diego, CA, USA},
  series    = {KDD '20},
  numpages  = {10}
}

@misc{yang2020lsp,
      title={Distilling Knowledge from Graph Convolutional Networks}, 
      author={Yiding Yang and Jiayan Qiu and Mingli Song and Dacheng Tao and Xinchao Wang},
      year={2021},
      eprint={2003.10477},
      archivePrefix={arXiv},
      primaryClass={cs.CV},
      url={https://arxiv.org/abs/2003.10477}, 
}

@inproceedings{zhang2022glnn,
  title     = {Graph-less Neural Networks: Teaching Old MLPs New Tricks via Distillation},
  author    = {Zhang, Shichang and Liu, Yozen and Sun, Yizhou and Shah, Neil},
  booktitle = {International Conference on Learning Representations},
  year      = {2022},
  publisher = {OpenReview.net},
  address   = {Virtual},
  numpages  = {12}
}

@inproceedings{feng2022freekd,
  title={FreeKD: Free-direction Knowledge Distillation for Graph Neural Networks},
  author={Feng, Kaituo and Li, Changsheng and Yuan, Ye and Wang, Guoren},
  booktitle={Proceedings of the ACM SIGKDD Conference on Knowledge Discovery and Data Mining},
  year={2022},
  publisher={ACM},
  address={Washington,United States},
  pages={357--366},
  numpages={10}
}

@inproceedings{zhang2021rod,
  title     = {ROD: Reception-aware Online Distillation for Sparse Graphs},
  author    = {Zhang, Wentao and Jiang, Yuezihan and Li, Yang and Sheng, Zeang and Shen, Yu and Miao, Xupeng and Wang, Liang and Yang, Zhi and Cui, Bin},
  booktitle = {Proceedings of the 27th ACM SIGKDD Conference on Knowledge Discovery and Data Mining},
  year      = {2021},
  publisher = {Association for Computing Machinery},
  address   = {New York, NY, USA},
  location  = {Virtual Event, Singapore},
  series    = {KDD '21},
  numpages  = {11}
}

@inproceedings{tian2023nosmog,
  title={Learning MLPs on Graphs: A Unified View of Effectiveness, Robustness, and Efficiency},
  author={Tian, Yijun and Zhang, Chuxu and Guo, Zhichun and Zhang, Xiangliang and Chawla, Nitesh V.},
  booktitle={International Conference on Learning Representations},
  year={2023},
  publisher={ICLR},
  address={Virtual},
  numpages = {12}
}

@inproceedings{yang2022gkd,
  title     = {Geometric Knowledge Distillation: Topology Compression for Graph Neural Networks},
  author    = {Yang, Chenxiao and Wu, Qitian and Yan, Junchi},
  booktitle = {Advances in Neural Information Processing Systems},
  year      = {2022},
  address   = {Virtual},
  numpages  = {18},
  publisher = {Curran Associates Inc.},
}

@inproceedings{yu2022sail,
  title     = {SAIL: Self-Augmented Graph Contrastive Learning},
  author    = {Yu, Lu and Pei, Shichao and Ding, Lizhong and Zhou, Jun and Li, Longfei and Zhang, Chuxu and Zhang, Xiangliang},
  booktitle = {Proceedings of the AAAI Conference on Artificial Intelligence},
  year      = {2022},
  address   = {Virtual},
  publisher = {AAAI Press},
  numpages  = {9}
}

@inproceedings{yun2022lte4g,
  title     = {LTE4G: Long-tail Experts for Graph Neural Networks},
  author    = {Yun, Sukwon and Kim, Kibum and Yoon, Kanghoon and Park, Chanyoung},
  booktitle = {Proceedings of the 31st ACM International Conference on Information and Knowledge Management},
  year      = {2022},
  publisher = {Association for Computing Machinery},
  address   = {New York, NY, USA},
  location  = {Atlanta, GA, USA},
  series    = {CIKM '22},
  numpages  = {10}
}

@misc{yao2025moe,
      title={DA-MoE: Addressing Depth-Sensitivity in Graph-Level Analysis through Mixture of Experts}, 
      author={Zelin Yao and Chuang Liu and Xianke Meng and Yibing Zhan and Jia Wu and Shirui Pan and Wenbin Hu},
      year={2024},
      eprint={2411.03025},
      archivePrefix={arXiv},
      primaryClass={cs.LG},
      url={https://arxiv.org/abs/2411.03025}, 
}

@inproceedings{guo2025graphmore,
  title={GraphMoRE: Mitigating Topological Heterogeneity via Mixture of Riemannian Experts},
  author={Guo, Zihao and Sun, Qingyun and Yuan, Haonan and Fu, Xingcheng and Zhou, Min and Gao, Yisen and Li, Jianxin},
  booktitle={Proceedings of the AAAI Conference on Artificial Intelligence},
  volume={39},
  pages={11754--11762},
  year={2025},
  publisher = {AAAI Press},
  address={Philadelphia, Pennsylvania}
}

@article{liu5084903distilling,
  title    = {Distilling Multi-Teacher Knowledge from Distinct Graph Neural Networks},
  author   = {Liu, Jing and Yue, Tianai and Yang, Chuanguang and Li, Yuqi and Hao, Qinfen and Li, Xiang and Wen, Shiping},
  journal  = {SSRN Electronic Journal},
  year     = {2025},
  volume   = {5084903},
  numpages = {34}
}

@article{fedus2022switch,
  title={Switch transformers: Scaling to trillion parameter models with simple and efficient sparsity},
  author={Fedus, William and Zoph, Barret and Shazeer, Noam},
  journal={Journal of Machine Learning Research},
  volume={23},
  number={120},
  pages={1--39},
  year={2022}
}

@article{jacobs1991adaptive,
  title={Adaptive mixtures of local experts},
  author={Jacobs, Robert A and Jordan, Michael I and Nowlan, Steven J and Hinton, Geoffrey E},
  journal={Neural computation},
  volume={3},
  number={1},
  pages={79--87},
  year={1991},
  publisher={MIT Press}
}

@article{wu2023graphmetro,
  title    = {GraphMETRO: Mitigating Complex Graph Distribution Shifts via Mixture of Aligned Experts},
  author   = {Wu, Shirley and Cao, Kaidi and Ribeiro, Bruno and Zou, James and Leskovec, Jure},
  journal  = {arXiv preprint arXiv:2312.04693},
  year     = {2023},
  volume   = {abs/2312.04693},
  numpages = {39}
}

@article{auer2002finite,
  title={Finite-time analysis of the multiarmed bandit problem},
  author={Auer, Peter and Cesa-Bianchi, Nicol{\`o} and Fischer, Paul},
  journal={Machine Learning},
  volume={47},
  number={2-3},
  pages={235--256},
  year={2002},
  publisher={Springer}
}

@article{grotschla2024benchmarking,
  title    = {Benchmarking Positional Encodings for GNNs and Graph Transformers},
  author   = {Gr{\"o}tschla, Florian and Xie, Jiaqing and Wattenhofer, Roger},
  journal  = {arXiv preprint arXiv:2411.12732},
  year     = {2024},
  volume   = {abs/2411.12732},
  numpages = {12}
}

@inproceedings{Khatua_2023, series={KDD ’23},
   title={IGB: Addressing The Gaps In Labeling, Features, Heterogeneity, and Size of Public Graph Datasets for Deep Learning Research},
   url={http://dx.doi.org/10.1145/3580305.3599843},
   address = {New York, NY, USA},
   DOI={10.1145/3580305.3599843},
   booktitle={Proceedings of the 29th ACM SIGKDD Conference on Knowledge Discovery and Data Mining},
   publisher={ACM},
   author={Khatua, Arpandeep and Mailthody, Vikram Sharma and Taleka, Bhagyashree and Ma, Tengfei and Song, Xiang and Hwu, Wen-mei},
   year={2023},
   month=aug, pages={4284–4295},
   collection={KDD ’23} }

@article{wu2020comprehensive,
  title={A comprehensive survey on graph neural networks},
  author={Wu, Zonghan and Pan, Shirui and Chen, Fengwen and Long, Guodong and Zhang, Chengqi and Yu, Philip S},
  journal={IEEE transactions on neural networks and learning systems},
  volume={32},
  number={1},
  pages={4--24},
  year={2020},
  publisher={IEEE}
}

@article{10.1162/qss_a_00021,
    author = {Wang, Kuansan and Shen, Zhihong and Huang, Chiyuan and Wu, Chieh-Han and Dong, Yuxiao and Kanakia, Anshul},
    title = {Microsoft Academic Graph: When experts are not enough},
    journal = {Quantitative Science Studies},
    volume = {1},
    number = {1},
    pages = {396-413},
    year = {2020},
    month = {02},
    issn = {2641-3337},
    doi = {10.1162/qss_a_00021},
    url = {https://doi.org/10.1162/qss\_a\_00021},
    eprint = {https://direct.mit.edu/qss/article-pdf/1/1/396/1760880/qss\_a\_00021.pdf},
}

@misc{mcauley2015inferringnetworkssubstitutablecomplementary,
      title={Inferring Networks of Substitutable and Complementary Products}, 
      author={Julian McAuley and Rahul Pandey and Jure Leskovec},
      year={2015},
      eprint={1506.08839},
      archivePrefix={arXiv},
      primaryClass={cs.SI},
       
}

@misc{vesselgraph,
  doi = {10.5281/ZENODO.5301621},
  
  url = {https://zenodo.org/record/5301621},author = {{Suprosanna} and {Jocpae}
},
  title = {jocpae/VesselGraph: First public release},
  
  publisher = {Zenodo},
  
  year = {2021},
  
  copyright = {Open Access}
}

@misc{chen2022samlpdistillinggraphknowledge,
      title={SA-MLP: Distilling Graph Knowledge from GNNs into Structure-Aware MLP}, 
      author={Jie Chen and Shouzhen Chen and Mingyuan Bai and Junbin Gao and Junping Zhang and Jian Pu},
      year={2022},
      eprint={2210.09609},
      archivePrefix={arXiv},
      primaryClass={cs.LG},
      url={https://arxiv.org/abs/2210.09609}, 
}

@misc{wang2020deepgraphlibrarygraphcentric,
      title={Deep Graph Library: A Graph-Centric, Highly-Performant Package for Graph Neural Networks}, 
      author={Minjie Wang and Da Zheng and Zihao Ye and Quan Gan and Mufei Li and Xiang Song and Jinjing Zhou and Chao Ma and Lingfan Yu and Yu Gai and Tianjun Xiao and Tong He and George Karypis and Jinyang Li and Zheng Zhang},
      year={2020},
      eprint={1909.01315},
      archivePrefix={arXiv},
      primaryClass={cs.LG},
      url={https://arxiv.org/abs/1909.01315}, 
}

@article{zhu2025simplifying,
  title={Simplifying distributed neural network training on massive graphs: Randomized partitions improve model aggregation},
  author={Zhu, Jiong and Reganti, Aishwarya and Huang, Edward W and Dickens, Charles and Rao, Nikhil and Subbian, Karthik and Koutra, Danai},
  journal={ACM Transactions on Knowledge Discovery from Data},
  volume={19},
  number={1},
  pages={1--26},
  year={2025},
  publisher={ACM New York, NY}
}

@inproceedings{wu2019simplifying,
  title = 	 {Simplifying Graph Convolutional Networks},
  author =       {Wu, Felix and Souza, Amauri and Zhang, Tianyi and Fifty, Christopher and Yu, Tao and Weinberger, Kilian},
  booktitle = 	 {Proceedings of the 36th International Conference on Machine Learning},
  pages = 	 {6861--6871},
  year = 	 {2019},
  editor = 	 {Chaudhuri, Kamalika and Salakhutdinov, Ruslan},
  address = {Long Beach, California, USA},
  volume = 	 {97},
  series = 	 {Proceedings of Machine Learning Research},
  month = 	 {09--15 Jun},
  publisher =    {PMLR},
  url = 	 {https://proceedings.mlr.press/v97/wu19e.html},
}

@article{frasca2020sign,
  title={SIGN: Scalable Inception Graph Neural Networks},
  author={Emanuele Rossi and Fabrizio Frasca and Benjamin Paul Chamberlain and Davide Eynard and Michael M. Bronstein and Federico Monti},
  journal={ArXiv},
  year={2020},
  pages={15},
  volume={abs/2004.11198},
  url={https://api.semanticscholar.org/CorpusID:216080440}
}

@inproceedings{tsourakakis2014fennel,
author = {Tsourakakis, Charalampos and Gkantsidis, Christos and Radunovic, Bozidar and Vojnovic, Milan},
title = {FENNEL: streaming graph partitioning for massive scale graphs},
year = {2014},
isbn = {9781450323512},
publisher = {Association for Computing Machinery},
address = {New York, NY, USA},
url = {https://doi.org/10.1145/2556195.2556213},
doi = {10.1145/2556195.2556213},
booktitle = {Proceedings of the 7th ACM International Conference on Web Search and Data Mining},
pages = {333–342},
numpages = {10},
location = {New York, New York, USA},
series = {WSDM '14}
}

@inproceedings{mcqueen1967some,
  title={Some methods of classification and analysis of multivariate observations},
  author={McQueen, James B},
  booktitle={Proc. of 5th berkeley symposium on math. stat. and prob.},
  pages={281--297},
  year={1967},
  publisher={University of California Press},
  address={California}
}

@article{du2020agree,
  title={Agree to disagree: Adaptive ensemble knowledge distillation in gradient space},
  author={Du, Shangchen and You, Shan and Li, Xiaojie and Wu, Jianlong and Wang, Fei and Qian, Chen and Zhang, Changshui},
  journal={advances in neural information processing systems},
  volume={33},
  pages={12345--12355},
  year={2020}
}

@inproceedings{shi2025accurate,
  title={Accurate and scalable graph neural networks via message invariance},
  author={Shi, Zhihao and Wang, Jie and Zhuang, Zhiwei and Liang, Xize and Li, Bin and Wu, Feng},
  booktitle={International Conference on Learning Representations},
  volume={2025},
  pages={19920--19951},
  year={2025},
  publisher={ICLR},
  address={Singapore}
}

@inproceedings{li2026scalegnn,
author = {Li, Xiang and Qi, Jianpeng and Liu, Haobing and Cao, Yuan and Chao, Guoqing and Zhao, Zhongying and Dong, Junyu and Liu, Xinwang and Yu, Yanwei},
title = {ScaleGNN: Towards Scalable Graph Neural Networks via Adaptive High-order Neighboring Feature Fusion},
year = {2026},
isbn = {9798400723070},
publisher = {Association for Computing Machinery},
address = {New York, NY, USA},
url = {https://doi.org/10.1145/3774904.3792347},
doi = {10.1145/3774904.3792347},
booktitle = {Proceedings of the ACM Web Conference 2026},
pages = {980–991},
numpages = {12},
location = {Dubai, United Arab Emirates},
series = {WWW '26}
}

@inproceedings{zheng2022distributed,
author = {Zheng, Da and Song, Xiang and Yang, Chengru and LaSalle, Dominique and Karypis, George},
title = {Distributed Hybrid CPU and GPU training for Graph Neural Networks on Billion-Scale Heterogeneous Graphs},
year = {2022},
isbn = {9781450393850},
publisher = {Association for Computing Machinery},
address = {New York, NY, USA},
url = {https://doi.org/10.1145/3534678.3539177},
doi = {10.1145/3534678.3539177},
booktitle = {Proceedings of the 28th ACM SIGKDD Conference on Knowledge Discovery and Data Mining},
pages = {4582–4591},
numpages = {10},
location = {Washington DC, USA},
series = {KDD '22}
}

@inproceedings{zhang2022graph,
author = {Zhang, Wentao and Yin, Ziqi and Sheng, Zeang and Li, Yang and Ouyang, Wen and Li, Xiaosen and Tao, Yangyu and Yang, Zhi and Cui, Bin},
title = {Graph Attention Multi-Layer Perceptron},
year = {2022},
isbn = {9781450393850},
publisher = {Association for Computing Machinery},
address = {New York, NY, USA},
url = {https://doi.org/10.1145/3534678.3539121},
doi = {10.1145/3534678.3539121},
booktitle = {Proceedings of the 28th ACM SIGKDD Conference on Knowledge Discovery and Data Mining},
pages = {4560–4570},
numpages = {11},
location = {Washington DC, USA},
series = {KDD '22}
}

\newpage
\onecolumn

\appendix
\section*{Appendix}

\begin{enumerate}
    \item Proof of Theorem~3.1 \dotfill \pageref{app:predictive_coherence_proof}
    \item Structural Descriptors for SRP \dotfill \pageref{app:srp_features}
    \item Inter-Partition Graph Features \dotfill \pageref{app:ipg_features}
    \item Inference Procedure \dotfill \pageref{sec:inference}
    \item Experimental Settings \dotfill \pageref{app:exp_settings}
    \item Additional Experiments \dotfill \pageref{app:additional_experiments}
    \item UCB Regret Analysis \dotfill \pageref{app:ucb_regret}
    \item Dataset Descriptions \dotfill \pageref{app:datasets}
\end{enumerate}

\section{Theoretical Justifications}
\subsection{Proof of Theorem~3.1}
\label{app:predictive_coherence_proof}

\paragraph{Setup.}
Fix a structural regime $k$ with teacher index set $\mathcal{I}_k$,
a shared probe set $\Omega$ of prediction targets, and the student
parameters $\vartheta_k$ at a fixed iterate. The targets are nodes for
node classification or edges for link prediction. All frozen teachers
and the student are evaluated on the same probe inputs and graph
context. For each $i\in\mathcal{I}_k$ and $q\in\Omega$, write
$p_{i,q}=\pi_\tau(z_q^{T_i})$ and
$s_q=\pi_\tau(z_q^{S_k}(\vartheta_k))$, where
$\pi_\tau(z)=\operatorname{softmax}(z/\tau)$ and $\tau>0$.
Following the KD objective in the main text, define
\begin{align*}
\mathcal{L}^{(i,k)}_{\mathrm{KD}}(\Omega;\vartheta_k)
  &=\frac{1}{|\Omega|}\sum_{q\in\Omega}
    \operatorname{KL}(p_{i,q}\,\|\,s_q),\\
g_i&=\nabla_{\vartheta_k}
    \mathcal{L}^{(i,k)}_{\mathrm{KD}}(\Omega;\vartheta_k).
\end{align*}
The analysis concerns these teacher-induced KD gradients, not the
gradient of the combined supervised and KD objective. Let
$J_q=\partial z_q^{S_k}/\partial\vartheta_k$ and
$J_{\max}=\max_{q\in\Omega}\|J_q\|_2$, where the matrix norm is
spectral. As in Theorem~3.1, set
\begin{align*}
\delta_{ij}^2
  &=\frac{1}{|\Omega|}\sum_{q\in\Omega}
    \|p_{i,q}-p_{j,q}\|_2^2,\\
\Delta_k&=\max_{i,j\in\mathcal{I}_k}\delta_{ij},\qquad
G_{\min}=\min_{i\in\mathcal{I}_k}\|g_i\|_2>0.
\end{align*}
The positivity of $G_{\min}$ ensures that all gradient cosines
are well defined.

\paragraph{Teacher-induced gradient difference.}
Because the teachers are frozen, differentiating the KL divergence
with respect to the student logits gives
\begin{equation*}
\nabla_{z_q^{S_k}}\operatorname{KL}(p_{i,q}\,\|\,s_q)
  =\frac{1}{\tau}(s_q-p_{i,q}).
\end{equation*}
By the chain rule,
\begin{equation*}
g_i=\frac{1}{\tau|\Omega|}\sum_{q\in\Omega}
    J_q^\top(s_q-p_{i,q}).
\end{equation*}
Since the student parameters, probe inputs, and Jacobians are fixed
across teachers, the student-dependent terms cancel upon subtraction:
\begin{equation}
\label{eq:app_gradient_difference}
g_i-g_j=\frac{1}{\tau|\Omega|}\sum_{q\in\Omega}
    J_q^\top(p_{j,q}-p_{i,q}).
\end{equation}
Taking norms, using the spectral-norm bound, and applying
Cauchy--Schwarz to the probe-set average yields
\begin{align}
\|g_i-g_j\|_2
 &\leq \frac{J_{\max}}{\tau|\Omega|}
    \sum_{q\in\Omega}\|p_{i,q}-p_{j,q}\|_2\nonumber\\
 &\leq \frac{J_{\max}}{\tau}
    \left(\frac{1}{|\Omega|}\sum_{q\in\Omega}
    \|p_{i,q}-p_{j,q}\|_2^2\right)^{1/2}\nonumber\\
 &=\frac{J_{\max}}{\tau}\,\delta_{ij}.
 \label{eq:app_gradient_disagreement}
\end{align}

\paragraph{Pairwise gradient-conflict bound.}
For any $i,j\in\mathcal{I}_k$, define
$\rho_{ij}=1-\cos(g_i,g_j)$. The identity
\begin{equation*}
\begin{aligned}
\|g_i-g_j\|_2^2
 &=\bigl(\|g_i\|_2-\|g_j\|_2\bigr)^2\\
 &\quad+2\|g_i\|_2\|g_j\|_2\,\rho_{ij}
\end{aligned}
\end{equation*}
implies, since its first term is nonnegative,
\begin{align*}
\rho_{ij}
 &\leq \frac{\|g_i-g_j\|_2^2}
              {2\|g_i\|_2\|g_j\|_2}\\
 &\leq \frac{J_{\max}^2\delta_{ij}^2}
              {2\tau^2\|g_i\|_2\|g_j\|_2}\\
 &\leq \frac{J_{\max}^2\Delta_k^2}
              {2\tau^2G_{\min}^2}.
\end{align*}
Taking the maximum over $i,j\in\mathcal{I}_k$ proves
\begin{equation*}
\rho_k=\max_{i,j\in\mathcal{I}_k}\rho_{ij}
 \leq \frac{J_{\max}^2\Delta_k^2}{2\tau^2G_{\min}^2},
\end{equation*}
which is the first claim of Theorem~3.1.

\paragraph{Weighted aggregate-gradient bound.}
Let $\nu_i\geq 0$ satisfy
$\sum_{i\in\mathcal{I}_k}\nu_i=1$, and set
$\bar g_\nu=\sum_{i\in\mathcal{I}_k}\nu_i g_i$.
By the definition of $\rho_k$, every within-regime pair satisfies
$\cos(g_i,g_j)\geq 1-\rho_k$. Consequently,
\begin{align*}
\|\bar g_\nu\|_2^2
 &=\sum_{i,j\in\mathcal{I}_k}\nu_i\nu_j
    \langle g_i,g_j\rangle\\
 &=\sum_{i,j\in\mathcal{I}_k}\nu_i\nu_j
    \|g_i\|_2\|g_j\|_2\cos(g_i,g_j)\\
 &\geq(1-\rho_k)
    \left(\sum_{i\in\mathcal{I}_k}\nu_i\|g_i\|_2\right)^2.
\end{align*}
If $\rho_k<1$, the right-hand side is nonnegative, and taking
square roots establishes
\begin{equation*}
\left\|\sum_{i\in\mathcal{I}_k}\nu_i g_i\right\|_2
 \geq \sqrt{1-\rho_k}\,
    \sum_{i\in\mathcal{I}_k}\nu_i\|g_i\|_2.
\end{equation*}
This proves the second claim of Theorem~3.1.

\paragraph{Interpretation and scope.}
For fixed weights $\{\nu_i\}$, define the weighted KD objective
\[
\mathcal{L}_\nu(\vartheta_k)
= \sum_{i\in\mathcal{I}_k} \nu_i
\mathcal{L}^{(i,k)}_{\mathrm{KD}}(\Omega;\vartheta_k).
\]
Its gradient is denoted by $\bar{g}_\nu$. Since $G_{\min}>0$ and $\rho_k<1$,
the preceding inequality gives $\bar g_\nu\neq 0$; hence
\begin{equation*}
\left.\frac{d}{dh}
\mathcal{L}_\nu(\vartheta_k-h\bar g_\nu)
\right|_{h=0}
 =-\|\bar g_\nu\|_2^2<0.
\end{equation*}
Thus the weighted KD gradient defines a strict first-order descent
direction at the fixed iterate. In particular,
$J_{\max}\Delta_k<\sqrt{2}\tau G_{\min}$ is sufficient for
$\rho_k<1$. The result is local and conditional: SRP does not, by
itself, guarantee small predictive disagreement, and the theorem
does not establish convergence of the full training objective.
GraphDDR uses UCB to select one teacher per update while the student
parameters evolve. Interpreting $\nu_i$ as normalized selection
frequencies therefore relates the weighted bound to sequential
supervision only under a locally fixed-iterate approximation.

\section{Supplementary Results and Ablations}
\label{app:supplementary}

\subsection{Structural Descriptors for SRP}
\label{app:srp_features}

As described in Section~3.1, Structure-Regime Partitioning (SRP)
first applies FENNEL-based overpartitioning to obtain
$M=\eta N$ microregions $\{U_\mu\}_{\mu=1}^{M}$. Each microregion
is represented by five label-free statistics that characterize its
degree distribution, internal connectivity, and boundary exposure.
Let $n_\mu=|U_\mu|$, $d_v=\deg(v)$, and
$\ell_v=\log(1+d_v)$. Denote by $e_{\mu\nu}$ the number of
adjacency entries from $U_\mu$ to $U_\nu$, including both
directions when the graph is stored as a symmetric adjacency list.
Write $e_\mu^{\mathrm{in}}=e_{\mu\mu}$ and
$e_\mu^{\mathrm{out}}=\sum_{\nu\neq\mu}e_{\mu\nu}$. The five
components of $\mathbf{s}_\mu$ in Eq.~(1) are:
\begin{enumerate}
\item \textbf{Mean log-degree:}
$\bar\ell_\mu=n_\mu^{-1}\sum_{v\in U_\mu}\ell_v$,
which describes the typical connectivity scale while reducing the
influence of hubs.

\item \textbf{Log-degree dispersion:}
$\operatorname{std}_\mu(\ell)
=\bigl[n_\mu^{-1}\sum_{v\in U_\mu}
(\ell_v-\bar\ell_\mu)^2\bigr]^{1/2}$,
which measures variation in the log-degree distribution.

\item \textbf{Degree coefficient of variation:}
\[
\operatorname{CV}_\mu(\deg)
=\frac{\sigma_{d,\mu}}
{\max(\bar d_\mu,\varepsilon_{\rm num})},
\]
where $\bar d_\mu$ and $\sigma_{d,\mu}$ denote the
mean and standard deviation of degree, respectively,
and $\varepsilon_{\rm num}>0$ ensures numerical stability.

\item \textbf{Mean internal degree:}
$\overline{\deg}^{\,\mathrm{int}}_\mu
=e_\mu^{\mathrm{in}}/n_\mu$,
which quantifies the connectivity retained within $U_\mu$.

\item \textbf{Boundary-edge ratio:}
$r_\mu^{\mathrm{bdry}}
=e_\mu^{\mathrm{out}}/
\max(e_\mu^{\mathrm{in}}+e_\mu^{\mathrm{out}},1)$,
which measures exposure to nodes outside the microregion.
\end{enumerate}
These quantities require neither node labels nor spectral
computation. SRP standardizes each descriptor across the $M$
microregions, groups the resulting vectors using $k$-means, and
selects the number of structural regimes by the silhouette
criterion in Section~3.1. The regimes are assigned \emph{before}
the microregions are packed into workload-balanced partitions, so
each final partition inherits a single regime label.

\subsection{Inter-Partition Graph Features}
\label{app:ipg_features}

The inter-partition graph $G^{\mathrm{IP}}$ records connectivity
removed when graph partitions are made disjoint. Following
Eqs.~(3)--(4), let $w_{ij}$ count edges from partition $V_i$ to
$V_j$, $w_i=\sum_{j\ne i}w_{ij}$, and
$p_{ij}=w_{ij}/w_i$ when $w_i>0$ (and zero otherwise).
Let $a_i$ be the number of adjacency entries with both endpoints
in $V_i$. The router uses the following six fixed, lightweight
features of \emph{partition} $i$:
\begin{enumerate}
\item \textbf{Log-normalized connectivity:}
$\log(1+w_i)/\log(1+w_{\max})$, where
$w_{\max}=\max_j w_j$. This captures the total cross-partition
connectivity on a scale robust to large hubs (set to zero when
$w_{\max}=0$).

\item \textbf{Neighboring-partition diversity:}
$(N-1)^{-1}\sum_{j\ne i}\mathbf{1}[p_{ij}\geq 0.01]$.
This measures the fraction of external partitions receiving a
non-negligible share of partition $i$'s external edges.

\item \textbf{Cross-partition ratio:}
$w_i/\max(a_i+w_i,1)$, the fraction of adjacency entries
leaving $V_i$.

\item \textbf{Connectivity entropy:}
$-\sum_{j\ne i}p_{ij}\log p_{ij}/\log(N-1)$,
which measures how evenly external connectivity is distributed
among other partitions. Terms with $p_{ij}=0$ contribute zero;
when $N\leq2$ or $w_i=0$, the feature is defined as zero.

\item \textbf{Maximum external connectivity:}
$\max_{j\ne i}p_{ij}$, the largest share of external edges
reaching any single neighboring partition (zero if $w_i=0$).

\item \textbf{Weak-connection ratio:}
$(N-1)^{-1}\sum_{j\ne i}
\mathbf{1}[0<p_{ij}<0.05]$,
which measures the prevalence of weak, nonzero links to other
partitions.
\end{enumerate}
The six values form the fixed descriptor $\phi^{\mathrm{IP}}$
in Eq.~(4). It is computed once per partition, and every node
$v\in V_i$ receives the same context $\boldsymbol{\xi}_v$.
These features are used \emph{only} by the router; teachers and
student experts perform message passing on their respective local
subgraphs without inter-partition edges. Thus, routing recovers
coarse global context without full-graph propagation or spectral
positional encodings.


\subsection{Inference Procedure}
\label{sec:inference}
Algorithm~\ref{alg:graphddr_inference} summarizes inference with the trained GraphDDR model. All experts, the router, the thresholds, and the task head are frozen, and the per-partition contexts $\{\boldsymbol{\xi}_v\}$ are precomputed during the Divide stage, so inference requires no additional preprocessing. For a query node $v$, we write $i(v)$ for the index of the partition containing $v$; the node is evaluated on its own local subgraph $\mathcal{G}_{i(v)}$ only, consistent with training.

For each query node, the router scores all $K$ experts from the concatenated node features and inter-partition context, and the learnable thresholds $\{\beta_k\}$ determine the active set $\mathcal{A}_v$. When no expert exceeds its threshold, the single highest-gated expert is activated, so every node receives at least one expert. The node representation is the gate-weighted combination of the active experts' outputs, which the task head maps to the prediction. Although the router scores all $K$ experts, only the experts in $\mathcal{A}_v$ are evaluated, so per-node expert computation scales with $|\mathcal{A}_v|$ rather than $K$. For link prediction, the two endpoints of a candidate pair are routed independently and their representations are combined by the task-specific decoder.
\begin{algorithm}[t]
\caption{GraphDDR Inference}
\label{alg:graphddr_inference}
\begin{algorithmic}[1]
\REQUIRE Query nodes $\mathcal{V}_q$, partitions
$\{\mathcal{G}_i\}_{i=1}^{N}$, features $\mathbf{X}$,
precomputed contexts $\{\boldsymbol{\xi}_v\}$,
frozen experts $\{S_k\}_{k=1}^{K}$, router $R$,
thresholds $\{\beta_k\}_{k=1}^{K}$, task head $f_\theta$
\ENSURE Predictions $\{\hat{\mathbf{y}}_v\}_{v\in\mathcal{V}_q}$

\FORALL{$v\in\mathcal{V}_q$}
    \STATE Compute gates
    $\boldsymbol{\alpha}_v =
    \sigma(R([\mathbf{x}_v\Vert\boldsymbol{\xi}_v]))$
    \STATE Activate
    $\mathcal{A}_v=\{k\in[K]:\alpha_{v,k}>\beta_k\}$
    \IF{$\mathcal{A}_v=\emptyset$}
        \STATE $\mathcal{A}_v\gets
        \{\arg\max_{k\in[K]}\alpha_{v,k}\}$
    \ENDIF
    \STATE $\mathbf{h}_v\gets
    \sum_{k\in\mathcal{A}_v}\alpha_{v,k}
    [S_k(\mathcal{G}_{i(v)},\mathbf{X}_{i(v)})]_v$
    \STATE $\hat{\mathbf{y}}_v\gets f_\theta(\mathbf{h}_v)$
\ENDFOR
\RETURN $\{\hat{\mathbf{y}}_v\}_{v\in\mathcal{V}_q}$
\end{algorithmic}
\end{algorithm}

\subsection{Experimental Settings}
\label{app:exp_settings}

We follow the dataset splits and evaluation metrics reported in
the main paper. All results are averaged over ten independent
runs and reported as mean $\pm$ standard deviation. The baseline
configurations and the three GraphDDR training stages are detailed
below. Efficiency measurements use end-to-end elapsed time,
including method-specific preprocessing, and peak per-GPU memory,
as in Table~4 of the main paper.

\subsubsection{System Configuration}
All experiments use a server with two 64-core Intel Xeon
Platinum 8562Y+ CPUs, 512~GB of system memory, and four
NVIDIA A40 GPUs (48~GB each). The software environment includes
Ubuntu 22.04.5 LTS, GCC 10.5.0, CUDA 11.8, PyTorch 2.1.2,
and DGL 2.5.

\subsubsection{Multi-GPU Training Implementation}
\label{appendix:multigpu}
\paragraph{Teacher and student execution.}
The $N$ partition-local teachers are distributed across the
available GPUs. Each device processes its assigned teachers
sequentially, while different devices train in parallel. The $K$
regime-wise students are likewise assigned across devices; each
student learns from the frozen teachers of its own regime.
Neither stage requires gradient synchronization \emph{between}
independently trained teachers or students. Because teacher
message passing is restricted to a single partition, its working
graph need not fit the entire input graph in GPU memory.
\paragraph{Router execution.}
After distillation, the students are frozen. We train the router,
expert thresholds, and task head using distributed data parallel
execution; unlike the independent teacher/student stages, this
step synchronizes the trainable parameters across GPUs.
Teacher and student stage timings are measured by elapsed
wall-clock time, consistent with the main-paper efficiency
protocol.

\subsubsection{Standard GNN Baselines}
We use the benchmark recommended configurations for the
GraphSAGE and GCN baselines where available
\cite{hu2020ogb,Khatua_2023}. For GraphSAGE on
\texttt{ogbn-papers100M}, the learning rate is $0.01$, dropout
is $0.3$, and weight decay is $0.0005$. For the IGB benchmarks,
we perform neighborhood sampling and batched inference on GPU
rather than relying on full-neighborhood CPU inference. Such
settings are applied consistently to the corresponding
backbone comparisons; methods with distinct architectures retain
their own recommended implementations.

\begin{table}[t]
\centering
\setlength{\tabcolsep}{5pt}
\renewcommand{\arraystretch}{1.05}
\caption{ClusterGCN hyperparameters. Partitions denotes the
number of graph clusters.}
\label{tab:hyperparameters_clustergcn}
\begin{tabular}{lrrr}
\toprule
\textbf{Dataset} & \textbf{Partitions} & \textbf{LR} & \textbf{Dropout} \\
\midrule
\multicolumn{4}{l}{\textit{Node classification}} \\
\addlinespace[2pt]
ogbn-products   & 320 & 0.01   & 0.5 \\
ogbn-papers100M & 640 & 0.01   & 0.0 \\
IGB-Large       & 640 & 0.001  & 0.2 \\
IGB-HOM         & 640 & 0.001  & 0.2 \\
\midrule
\multicolumn{4}{l}{\textit{Link prediction}} \\
\addlinespace[2pt]
ogbl-collab     & 64  & 0.001  & 0.0 \\
ogbl-ppa        & 256 & 0.001  & 0.0 \\
ogbl-vessel     & 320 & 0.01   & 0.0 \\
ogbl-citation2  & 320 & 0.0005 & 0.0 \\
\bottomrule
\end{tabular}
\end{table}

\subsubsection{ClusterGCN Hyperparameters}
\label{app:clustergcn_settings}
Table~\ref{tab:hyperparameters_clustergcn} shows
ClusterGCN settings. The number of clusters is $32N$ for the
listed datasets except \texttt{ogbl-collab}, for which we use
64 clusters with $N=4$. Thus, ClusterGCN uses smaller clusters
than GraphDDR's teacher partitions rather than identically sized
partitions. Each training batch samples 32 clusters. Evaluation
batch sizes are 8192 for the two OGB node-classification datasets,
32768 for IGB, and 65536 for link prediction. Where
neighborhood sampling is used, the fanouts are $[15,10,5]$ for
\texttt{ogbn-papers100M} and $[5,10]$ for the IGB datasets.

\begin{table}[t]
\centering
\setlength{\tabcolsep}{5pt}
\renewcommand{\arraystretch}{1.05}
\caption{GraphSAINT hyperparameters. Batch Size denotes the
random-walk sampling budget used for training.}
\label{tab:hyperparameters_graphsaint}
\begin{tabular}{lrrr}
\toprule
\textbf{Dataset} & \textbf{Batch Size} & \textbf{LR} & \textbf{Dropout} \\
\midrule
\multicolumn{4}{l}{\textit{Node classification}} \\
\addlinespace[2pt]
ogbn-products   & 70000   & 0.01   & 0.5 \\
ogbn-papers100M & 1850000 & 0.01   & 0.0 \\
IGB-Large       & 1850000 & 0.001  & 0.2 \\
IGB-HOM         & 4300000 & 0.001  & 0.2 \\
\midrule
\multicolumn{4}{l}{\textit{Link prediction}} \\
\addlinespace[2pt]
ogbl-collab     & 400  & 0.01   & 0.0 \\
ogbl-ppa        & 8000 & 0.01   & 0.0 \\
ogbl-vessel     & 500  & 0.01   & 0.0 \\
ogbl-citation2  & 6000 & 0.0005 & 0.0 \\
\bottomrule
\end{tabular}
\end{table}

\subsubsection{GraphSAINT Hyperparameters}
\label{app:graphsaint_settings}
We use random-walk-based GraphSAINT sampling with walk lengths
of three for node classification and two for link prediction.
Table~\ref{tab:hyperparameters_graphsaint} reports the
sampling budgets used for each dataset. Sampling budgets are dataset-specific, reflecting different graph
sizes and task requirements, and are reported in
Table~\ref{tab:hyperparameters_graphsaint}. 
Evaluation batch sizes are 8192 for
\texttt{ogbn-products} and \texttt{ogbn-papers100M},
32768 for IGB, and 65536 for link prediction.
The sampled backbones use fanouts of $[15,10,5]$
for \texttt{ogbn-papers100M} and $[5,10]$ for IGB.

\subsubsection{MoE and Distillation Baselines}
For GMoE and DA-MoE, the number of experts is matched to
GraphDDR's distilled expert count $K$ on each dataset. Other
training configurations follow the respective baseline
implementations and compatible OGB/IGB task settings. MSKD is
included as a multi-teacher distillation baseline in the main
experiments and as an alternative teacher-selection mechanism in
the ablation of Table~6.

\begin{table*}[t]
\centering
\setlength{\tabcolsep}{4.5pt}
\renewcommand{\arraystretch}{1.05}
\caption{GraphDDR hyperparameters for teacher/student and router
training. $N$ and $K$ are the number of teachers and distilled
experts, respectively. Entries separated by a slash give
teacher/student settings; otherwise the values are shared.
LR: learning rate; Drop.: dropout; WD: weight decay.}
\label{tab:ddr_hyperparameters}
\begin{tabular}{lccccc@{\hspace{12pt}}cccc}
\toprule
 & \multicolumn{5}{c}{\textbf{Teacher / Student}}
 & \multicolumn{4}{c}{\textbf{Router}} \\
\cmidrule(lr){2-6}\cmidrule(lr){7-10}
\textbf{Dataset} & \textbf{$N$} & \textbf{$K$} & \textbf{Epochs} & \textbf{LR} & \textbf{Drop.}
 & \textbf{Epochs} & \textbf{LR} & \textbf{Drop.} & \textbf{WD} \\
\midrule
\multicolumn{10}{l}{\textit{Node classification}} \\
\addlinespace[2pt]
ogbn-products & 10 & 5 & 300/600 & 0.001 & 0.5 & 500 & 0.01 & 0.5 & 0.001 \\
ogbn-papers100M & 20 & 6 & 100/200 & 0.0005 & 0.5 & 200 & 0.001 & 0.5 & 0.0005 \\
IGB-Large & 20 & 3 & 10 & 0.005 & 0.1 & 10 & 0.005 & 0.1 & 0 \\
IGB-HOM & 20 & 3 & 15 & 0.005 & 0.1 & 15 & 0.005 & 0.1 & 0 \\
\midrule
\multicolumn{10}{l}{\textit{Link prediction}} \\
\addlinespace[2pt]
ogbl-collab & 4 & 2 & 200 & 0.001 & 0.0 & 100 & 0.001 & 0.0 & 0.0 \\
ogbl-ppa & 8 & 3 & 15 & 0.002/0.006 & 0.05 & 30 & 0.002 & 0.2 & 0.00005 \\
ogbl-vessel & 10 & 4 & 100 & 0.005/0.0005 & 0.1 & 50 & 0.005 & 0.1 & 0.0 \\
ogbl-citation2 & 10 & 3 & 30 & 0.001 & 0.0 & 30 & 0.001 & 0.0 & 0.0 \\
\bottomrule
\end{tabular}
\end{table*}

\subsubsection{GraphDDR Hyperparameters}
\paragraph{Teacher and student training.}
Table~\ref{tab:ddr_hyperparameters} gives the configurations
used in all three stages. Node-classification teachers and
students use three GNN layers except on IGB-Large and IGB-HOM,
where two layers are used; link-prediction GNNs use three layers.
The KD coefficient $\lambda$ in Eq.~(7) lies between $0.3$ and
$0.7$ for node classification and is $0.6$ for link prediction.
The distillation temperature $\tau$ lies between $1$ and $4$.
UCB teacher selection follows Eqs.~(8)--(9): after one warm-up
update per teacher, the student selects teachers using the UCB1
index with normalized rewards. No separate $\epsilon$-greedy
exploration probability is part of this formulation.

On \texttt{ogbn-products}, teacher and student models
are trained in full-batch mode. A batch size of 8192
is used on \texttt{ogbn-papers100M}, 32768 on IGB, and 65536 on the
link-prediction datasets. 
For neighborhood sampling, we use fanouts $[15,10,5]$
on \texttt{ogbn-papers100M} and $[5,10]$ on IGB.
Weight decay is $10^{-4}$ for IGB GNNs and zero
for link-prediction GNNs.

\paragraph{Router training.}
The router receives concatenated node features and the
precomputed partition context $\boldsymbol{\xi}_v$ and
selects among frozen student experts using the learnable
thresholds of Eq.~(12). As specified in Section~3.3, training
updates the router, thresholds, and task head on a sampled
router-training graph $G_r$, leaving the experts fixed. The
sampling rule targets $|V_r|\approx|V|/N$ rather than a
separate fixed dataset percentage. The loss and differentiable
threshold estimator are those stated in the main-paper Route
formulation; no additional auxiliary-loss terms are assumed here.
Router batch sizes are 8192 on the OGB node-classification
datasets, 32768 on IGB, and 65536 on link prediction. For the
sampled node-classification backbones, fanouts are $[15,10,5]$
on the two OGB datasets and $[5,10]$ on IGB.

\subsection{Additional Experiments}
\label{app:additional_experiments}

\begin{table*}[t]
\centering
\caption{Node-classification accuracy (\%) with GCN aggregation.
GraphDDR (GCN) replaces the GraphSAGE teacher/student backbone
used in the main experiments. Dataset sizes are shown as
(nodes, edges). OOM: out of GPU memory.}
\label{tab:nc_results_gcn}
\setlength{\tabcolsep}{3pt}
\renewcommand{\arraystretch}{1.05}
\small
\resizebox{\textwidth}{!}{%
\begin{tabular}{@{}llcccc@{}}
\toprule
\textbf{Type} & \textbf{Method}
& \textbf{ogbn-products}
& \textbf{ogbn-papers100M}
& \textbf{IGB-Large}
& \textbf{IGB-HOM} \\
& & (2.4M, 61.8M) & (111M, 1.6B)
& (100M, 1.22B) & (269M, 3.99B) \\
\midrule
\multirow{2}{*}{Standard GNN}
& GCN
& $76.05_{\pm0.01}$ & $52.84_{\pm1.47}$
& $47.96_{\pm0.03}$ & $59.37_{\pm0.04}$ \\
& GCN-DDP
& $70.66_{\pm0.71}$ & $55.20_{\pm1.33}$
& $37.30_{\pm0.01}$ & $56.26_{\pm0.04}$ \\
\midrule
\multirow{2}{*}{Partitioning}
& ClusterGCN
& $77.52_{\pm0.61}$ & OOM & OOM & OOM \\
& GraphSAINT
& $73.35_{\pm0.61}$ & $14.91_{\pm0.86}$
& OOM & OOM \\
\midrule
\multirow{2}{*}{MoE}
& GMoE
& $76.02_{\pm0.40}$ & $52.32_{\pm1.69}$
& $49.61_{\pm0.02}$ & OOM \\
& DA-MoE
& $75.71_{\pm0.15}$ & $54.52_{\pm3.37}$
& $47.90_{\pm0.01}$ & OOM \\
\midrule
Ours & \textbf{GraphDDR (GCN)}
& $\mathbf{78.46}_{\pm\mathbf{0.62}}$
& $\mathbf{58.70}_{\pm\mathbf{0.56}}$
& $\mathbf{51.75}_{\pm\mathbf{0.05}}$
& $\mathbf{61.16}_{\pm\mathbf{0.04}}$ \\
\bottomrule
\end{tabular}%
}
\end{table*}

\subsubsection{Node Classification with GCN Aggregation}
\label{app:node_gcn_agg}
To evaluate whether GraphDDR's effectiveness extends beyond
GraphSAGE, we replace its teachers and student experts with
GCNs while retaining the Divide--Distill--Route framework.
As shown in Table~\ref{tab:nc_results_gcn}, GraphDDR
outperforms all baselines across the four datasets,
achieving accuracies of $78.46\%$ on \texttt{ogbn-products},
$58.70\%$ on \texttt{ogbn-papers100M}, $51.75\%$ on
IGB-Large, and $61.16\%$ on IGB-HOM.
Notably, on IGB-Large, it improves upon both standalone GCN
($47.96\%$) and GMoE ($49.61\%$).
These results demonstrate that GraphDDR's benefits extend
beyond GraphSAGE to GCN-based architectures.
The GCN results complement the GraphSAGE-based evaluations
in Table~2, while the end-to-end efficiency results in
Table~4 correspond to the main-paper configuration.

\begin{table*}[t]
\centering
\setlength{\tabcolsep}{7pt}
\renewcommand{\arraystretch}{1.05}
\caption{Impact of teacher--student architecture on GraphDDR.
Values are accuracy (\%) for node classification and
Hits@100 (\%) for \texttt{ogbl-ppa}.}
\label{tab:arch_config}
\begin{tabular}{lccc}
\toprule
\textbf{Configuration} & \textbf{ogbn-products} & \textbf{ogbn-papers100M} & \textbf{ogbl-ppa} \\
\midrule
Same architecture & $\mathbf{79.14}_{\pm\mathbf{0.22}}$ & $\mathbf{66.32}_{\pm\mathbf{0.19}}$ & $\mathbf{20.92}_{\pm\mathbf{1.05}}$ \\
Different teacher & $77.62_{\pm0.23}$ & $64.12_{\pm0.11}$ & $17.72_{\pm0.26}$ \\
Different student & $77.70_{\pm0.35}$ & $61.53_{\pm0.63}$ & $15.94_{\pm0.64}$ \\
Different teacher and student & $77.36_{\pm0.26}$ & $60.92_{\pm0.50}$ & $15.43_{\pm1.13}$ \\
\midrule
GNN teachers, MLP students & $57.89_{\pm0.11}$ & $43.52_{\pm0.18}$ & $9.61_{\pm0.55}$ \\
\bottomrule
\end{tabular}
\end{table*}

\subsubsection{Teacher--Student Architecture Configurations}
\label{app:arch_configurations}
\paragraph{GNN-to-GNN distillation.}
We vary the teacher and student backbones while keeping the
remaining GraphDDR stages unchanged. Heterogeneous
configurations alternate GCN and GraphSAGE architectures across
the corresponding teacher or student pool. The homogeneous
configuration uses the same architecture throughout, matching
the main-paper setting. As shown in Table~\ref{tab:arch_config},
the homogeneous configuration performs best on all three
datasets. For example, heterogeneous teachers reduce
\texttt{ogbn-papers100M} accuracy from $66.32\%$ to $64.12\%$;
heterogeneous students reduce it further to $61.53\%$.
These results suggest that architecture compatibility can
facilitate distillation, although they do not preclude benefits
from different heterogeneous architecture choices.

\paragraph{GNN-to-MLP distillation.}
We also replace the student GNNs with MLPs while retaining GNN
teachers, motivated by work on graph knowledge distillation
\cite{chen2022samlpdistillinggraphknowledge}. As shown in
The last row of Table~\ref{tab:arch_config} shows that
predictive performance decreases substantially relative to the
homogeneous GNN configuration. For example, performance drops
from $66.32\%$ to $43.52\%$ on \texttt{ogbn-papers100M} and
from $20.92\%$ to $9.61\%$ Hits@100 on \texttt{ogbl-ppa}.
This suggests that retaining message-passing capacity in the
students is important for these graph tasks, even when the
teachers provide distilled supervision.

\subsection{UCB Regret Analysis}
\label{app:ucb_regret}
\begin{figure}[htb]
    \centering
    \includegraphics[width=0.70\linewidth]{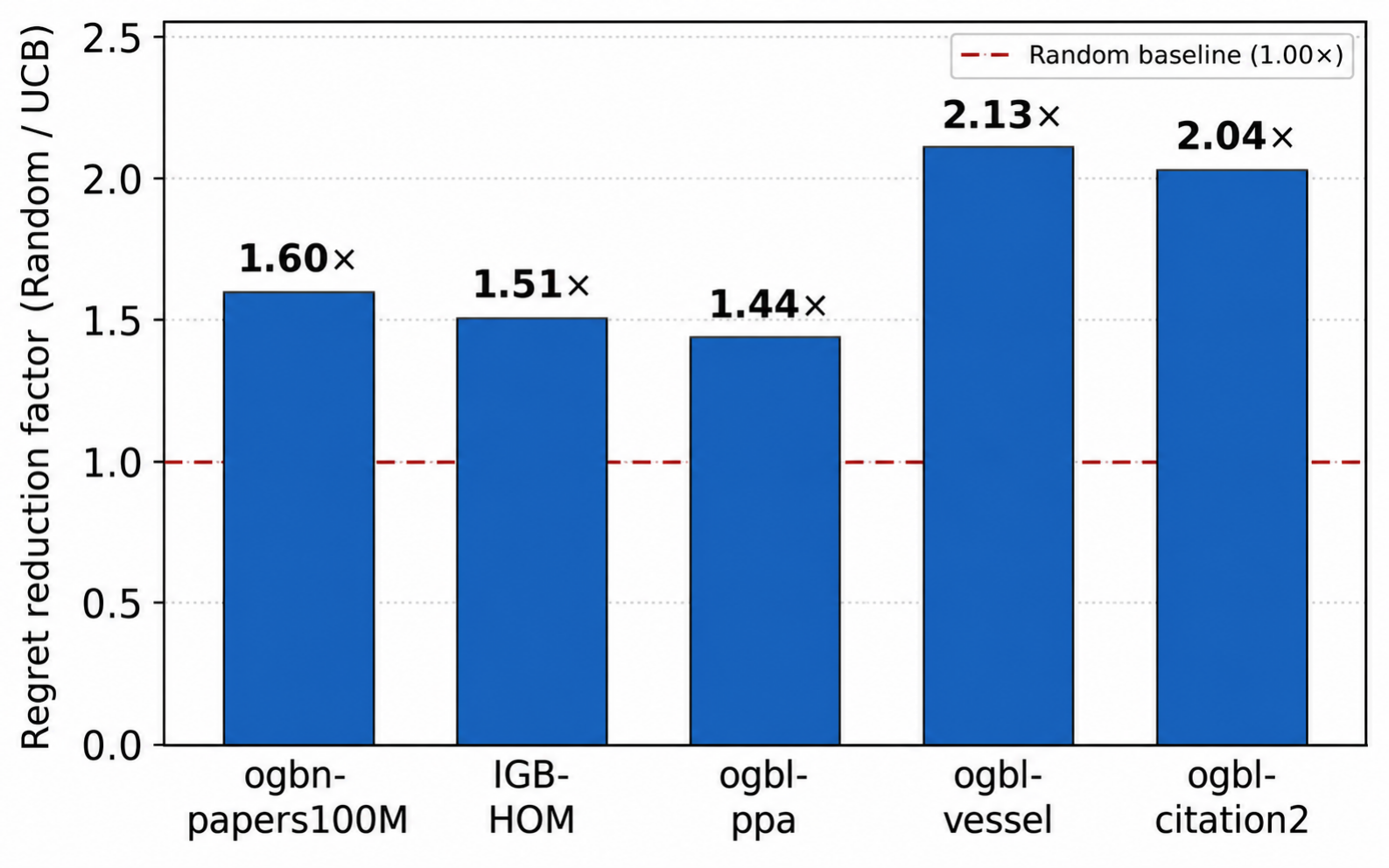}
    \caption{Regret reduction factor at the end of training, across all five benchmarks. Values above $1\times$ indicate UCB outperforms random teacher selection.}
    \label{fig:ucb_reduction}
\end{figure}

To verify that UCB teacher selection concentrates distillation on informative teachers rather than sampling uniformly, we measure the cumulative pseudo regret of the selection policy, i.e.\ the running sum of the gap between each pulled teacher's reward and that of the best teacher, aggregated across superclusters and runs. Compared against a random-selection baseline under an identical protocol, UCB attains consistently lower cumulative regret across all five benchmarks (Figure~\ref{fig:ucb_reduction}), confirming that the exploration bonus reliably identifies and exploits informative teachers.

\subsection{Dataset Descriptions}
\label{app:datasets}

We use the eight benchmarks listed in the dataset table of the
main paper. Below we summarize their graph semantics and tasks;
all reported results use the splits and metrics specified in the
main experiments.

\paragraph{Node classification.}
\begin{itemize}
\item \textbf{ogbn-products.} An Amazon co-purchasing network
\cite{mcauley2015inferringnetworkssubstitutablecomplementary}
whose nodes represent products and whose edges reflect frequent
co-purchases. Bag-of-words product features are used to predict
47 product categories, following the OGB split.

\item \textbf{ogbn-papers100M.} A directed citation network
containing approximately 111 million papers indexed by the
Microsoft Academic Graph (MAG) \cite{10.1162/qss_a_00021}.
Paper embeddings are used to predict subject categories for the
labeled arXiv subset, following the official OGB split.

\item \textbf{IGB-Large.} A homogeneous citation graph with
100 million papers and approximately 1.22 billion edges
\cite{Khatua_2023}. We use the 1024-dimensional text-derived
node features and the 19-class task specified in the main paper,
with the official 60/20/20 split. The raw features alone occupy
hundreds of gigabytes, motivating memory-efficient computation.

\item \textbf{IGB-HOM.} The homogeneous full-scale IGB citation
graph, containing approximately 269 million papers and 4 billion
edges \cite{Khatua_2023}. We use 1024-dimensional paper features,
the 19-class node classification task, and the official 60/20/20
split. The larger graph further stresses end-to-end computation
and memory usage.
\end{itemize}

\paragraph{Link prediction.}
\begin{itemize}
\item \textbf{ogbl-collab.} A MAG-derived author collaboration
graph with 128-dimensional author features and temporal,
weighted collaboration edges. The task predicts future
collaborations, evaluated by Hits@50.

\item \textbf{ogbl-ppa.} An undirected protein association graph
whose nodes represent proteins from 58 species and carry
species-indicator features. The task predicts unobserved
associations, evaluated by Hits@100.

\item \textbf{ogbl-vessel.} A spatial vessel network of the mouse
brain \cite{vesselgraph}. Nodes are vessel bifurcation points
with 3-dimensional spatial features; edges indicate vessel
segments. The task is missing-link prediction, evaluated by
ROC-AUC, using the benchmark's 80/10/10 split.

\item \textbf{ogbl-citation2.} A directed MAG citation graph
\cite{10.1162/qss_a_00021} with textual paper features and
temporal citation information. The task ranks held-out
references against negative candidates, evaluated using mean
reciprocal rank (MRR), following the official temporal split.
\end{itemize}

\end{document}